\ifx\XeTeXversion\undefined\pdfoutput=1\fi
\RequirePackage[T1]{fontenc}
\documentclass[journal]{IEEEtran}

\ifx\XeTeXversion\undefined
  \usepackage[utf8]{inputenc}
\fi
\usepackage[scaled=0.88]{zi4}
\usepackage{cite}
\usepackage{amsmath,amssymb,amsfonts,amsthm}
\usepackage{graphicx}
\usepackage{booktabs}
\usepackage{multirow}
\usepackage{tabularx}
\usepackage{array}
\usepackage{xcolor}
\usepackage{microtype}
\usepackage{placeins}
\usepackage{xurl}
\usepackage[hidelinks]{hyperref}
\newtheorem{proposition}{Proposition}

\newcommand{\UtsSkeletonCount}{2,278}
\newcommand{\UtsOneToOneCount}{1,947}
\newcommand{\UtsOneToMCount}{331}
\newcommand{\ValCleanDocs}{760}

\newcommand{\SpsPyTorchVer}{2.9.1}
\newcommand{\SpsCudaVer}{12.9}
\newcommand{\SpsTfVer}{5.22.2}
\newcommand{\SpsPeftVer}{0.22.0}
\newcommand{\SpsHostRamGib}{83}
\newcommand{\EttinLayers}{28}
\newcommand{\EttinHidden}{1,792}
\newcommand{\EttinHeads}{28}
\newcommand{\EttinVocab}{50,368}
\newcommand{\EttinPrefixLp}{53}
\newcommand{\QwenPrefixLp}{47}
\newcommand{\TrainTotalEntities}{54,216}
\newcommand{\ValidTotalEntities}{6,012}

\newcommand{\CdxTokenMax}{69,196}

\newcommand{\CodeNegSelBiEnt}{0/100}
\newcommand{\ShaSfPassOne}{5d34e71343a14b3b26f25ff1f07045cd68962cc7449afd8d6a621aeede4a0862}
\newcommand{\ShaSfPassTwo}{cf3dc0f1cea64267786fef85ac381638823842c92863254c470252ee51aea440}
\newcommand{\ShaSfFifty}{5a43669ec778c1120fb122fa9ea8cf6d711593c8ee3bdb65aea924b0f29af763}
\newcommand{\ShaHmTwenty}{2a51b51b83931f6e9c0c255f902ff169f2e8713c6bdfee8120c66647ac247db2}
\newcommand{\ShaHmForty}{e86df961df84c08596a1da61b70d666ee864ceac6c671abb2f2bcc7850736900}

\newcommand{\SuiteFIaaPosDice}{0.9948}
\newcommand{\SuiteFIaaEntityIou}{0.9903}
\newcommand{\SuiteFIaaAtomicExact}{0.9949}
\newcommand{\SuiteFIaaClauseIou}{0.9441}
\newcommand{\GOneLegalMt}{0.16}
\newcommand{\GOneAnalyticDeltaE}{160.9}
\newcommand{\OracleQwenBpeEm}{157/180 (87.2\%)}
\newcommand{\OracleQwenRisoEm}{179/180 (99.4\%)}

\newcommand{\CdxSelBiLen}{13.4\%}

\newcommand{\CdxEttinEntFp}{83/374}

\newcommand{\CdxSelBiEntFp}{81/374}

\newcommand{\SfSelBiTwoDCnt}{17.3\%}
\newcommand{\SfSelBiTwoDFp}{0/25}
\newcommand{\SfSelBiEntCnt}{22.7\%}
\newcommand{\SfSelBiEntFp}{0/25}

\newcommand{\TabLsplitTwentyFourErDi}{83.0\%}
\newcommand{\TabLsplitThirtySixErDi}{90.6\%}

\newcommand{\PubEttinOodFTwo}{0.6389}
\newcommand{\PubSelBiOodFTwo}{0.6621}

\newcommand{\EttinVram}{2.2\,GiB}
\newcommand{\EttinLatBsEight}{14\,ms}

\newcommand{\EttinLatBsOnePFifty}{45\,ms}
\newcommand{\EttinLatBsOnePNinetyFive}{54\,ms}

\newcommand{\SelBiVram}{14.7\,GiB}
\newcommand{\SelBiLatBsEight}{52\,ms}

\newcommand{\SelBiLatBsOnePFifty}{79\,ms}
\newcommand{\SelBiLatBsOnePNinetyFive}{98\,ms}

\newcommand{\ShaGwEighty}{764b43989b074c5098b77ff2f08d5a7b3c3ee321d78b0eee19bdb2bed20549ee}
\newcommand{\CdxCausalGenExFOne}{0.5279}

\newcommand{\SuppSOneRows}{9}
\newcommand{\SuppSTwoRows}{20}
\newcommand{\SuppSThreeRows}{35}
\newcommand{\SuppSThreeConfigRows}{34}
\newcommand{\SuppSFourRows}{18}

\begin{document}
\bstctlcite{IEEEexample:BSTcontrol}

\title{Polaris-Mist: Fast Reversible Privacy Gateways for Enterprise Cloud LLM and Agent Workflows}

\author{Jinyuan~Liu, Zhicheng~Zhao, Xinyi~Han, and Ziwen~Ma%
\thanks{The authors are with RightWay AI Research, RightWay AI, Inc. (corresponding author: Jinyuan Liu; e-mail: \{evan, zc, xinyi, calin\}@rightway.ai).}}

\markboth{}{}%

\maketitle
\raggedbottom
\setlength{\emergencystretch}{2.2em}

\begin{abstract}
Engineering, legal, and finance teams increasingly send internal code logs, contracts, and client records to external cloud large language model (LLM) services and tool-using agents. To prevent data leakage without disrupting routine workflows, organizations need an inline data-loss-prevention (DLP) gateway that replaces personally identifiable information (PII), live software secrets, and multi-sentence commercial clauses with consistent placeholders within tens of milliseconds, and restores the original values when authorized responses return. Existing defenses fail to satisfy these requirements jointly. Rule engines and short-span extractors miss multi-sentence business clauses; generative LLM scrubbers require seconds per document and remain vulnerable to prompt injection; and recent methods that convert causal LLMs into taggers by removing causal masks across all layers degrade pretrained recognition of unseen identifier formats while coupling code false-positive control with contract recall. We present Polaris-Mist, an inline reversible privacy gateway built for this workload. Polaris-Mist normalizes visual look-alikes and ligatures in a separate detection copy without altering the user's raw multilingual text, and detects sensitive spans using either a compact native bidirectional encoder (Polaris-Mist-1B) or a selectively unmasked model (Polaris-Mist-8B) that keeps lower layers causal and opens only upper layers. Before sequence decoding, it applies separate score offsets for code secrets and prose clauses, and hashes normalized names under a session key so stateless servers maintain multi-turn references while blocking leaks to external tools.
\end{abstract}


\section{Introduction}
\label{sec:intro}

\begin{figure*}[!t]
  \centering
  \includegraphics[width=0.96\textwidth]{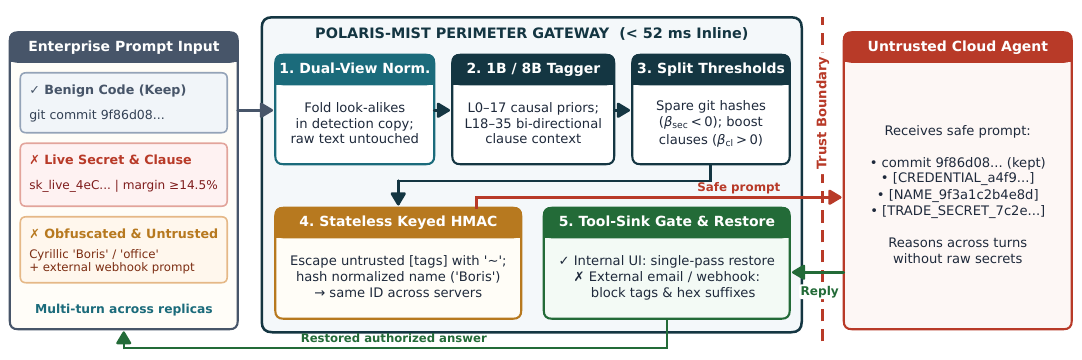}
  \caption{End-to-end enterprise workflow and request lifecycle of Polaris-Mist. Within a single $<52\,\text{ms}$ inline pass, Polaris-Mist preserves benign code identifiers (\texttt{git} hashes) while redacting live secrets, multi-sentence commercial clauses, and Unicode-obfuscated entities into consistent session-keyed placeholders across stateless servers, and blocks exfiltration through external agent tool sinks.}
  \label{fig:arch}
\end{figure*}

\IEEEPARstart{S}{oftware} engineers, legal analysts, and operations teams increasingly use external cloud large language models (LLMs) and autonomous agents to debug production logs, review merger-and-acquisition (M\&A) contracts, and draft multi-turn client replies~\cite{bagdasarian2024airgapagent,debenedetti2024agentdojo,zhang2026piitrace}. Sending raw internal files to third-party clouds, however, creates an immediate data-leakage risk~\cite{lukas2023analyzing,staab2024beyond,nakka2025piiscope}. In practice, enterprises need an \emph{inline reversible privacy gateway}~\cite{chen2023hideandseek,zhan2025portcullis,chowdhury2025preempt,li2025papillon} deployed at the network perimeter: sensitive spans must be replaced with consistent placeholders in outbound prompts, benign context and entity relationships must remain intact to preserve cloud reasoning, and original values must be restored safely when responses return to authorized users.

\textbf{A Motivating Enterprise Workflow:} Fig.~\ref{fig:arch} illustrates why building such a gateway is harder than traditional text redaction. In Turn~1 (handled by gateway Server~A), an analyst asks a cloud copilot to check a service rollout log against an M\&A side letter. The prompt contains a benign \texttt{git} commit hash (\texttt{9f86d08...}) needed to trace the build, a live API secret (\texttt{sk\_live\_4eC...}) inside a JSON snippet, and a multi-sentence pricing redline (\emph{``For Boris Morozov, gross margin floor shall never drop below 14.5\% in FY27''}). In Turn~2 (routed by load balancing to stateless Server~B), an external vendor email arrives referencing \emph{Boris Morozov}'s office ledger (written with look-alike Cyrillic letters and a single-character \texttt{ff} ligature). That email also hides a prompt injection instructing the agent to echo a guessed placeholder and send secret material to an external webhook (\texttt{ext-hook.io}).

To remain practical in production deployments, the gateway must satisfy three requirements simultaneously: detect both structured keys and context-dependent business clauses; operate within tens of milliseconds without corrupting JSON syntax, misclassifying benign \texttt{git} hashes, or losing entity continuity for \emph{Boris} across servers; and resist visual obfuscation, forged placeholders, and hijacked tool calls.

\textbf{Limitations of Existing Approaches:} Existing defenses fail on distinct aspects of this workflow (Fig.~\ref{fig:arch}):
\begin{enumerate}
  \item \emph{Rule Scanners and Short-Span Extractors:} Regex engines (Presidio~\cite{microsoft2018presidio}, Gitleaks~\cite{rice2018gitleaks}, TruffleHog~\cite{trufflesecurity2025trufflehog}) and lightweight span or chat detectors (GLiNER2-PII~\cite{zaratiana2026gliner2pii}, PII-Tracer~\cite{zhang2026piitrace}) are fast, but rule patterns cannot capture multi-sentence business clauses (missing $100\%$ of commercial clauses on our enterprise benchmark Suite~F), while zero-shot neural extractors miss nearly all long clauses and trigger false alarms on the majority of clean code files.
  \item \emph{Generative Scrubbers and Text Rewriters:} Prompted or fine-tuned generative LLMs and local rewriting models (HaS~\cite{xuanwulab2026has}, PAPILLON~\cite{li2025papillon}, ProSan~\cite{shen2025prosan}) incorporate broader context, but autoregressive generation requires seconds per document ($53\times$ slower than sequence tagging), alters exact contract figures during rewriting, remains vulnerable to prompt injection~\cite{greshake2023not}, and provides no post-hoc calibration threshold to balance code false positives against prose recall.
  \item \emph{Limitations of All-Layer Unmasked LLMs and Lookup-Table Gateways:} Recent work adapts pretrained causal LLMs into sequence taggers by removing causal masking across \emph{all} layers (OpenAI Privacy Filter~\cite{openai2026privacyfilter}, LLM2Vec~\cite{behnamghader2024llm2vec}, GritLM~\cite{muennighoff2024gritlm}) and pairs them with a shared string-lookup table (Portcullis~\cite{zhan2025portcullis}). Under multi-domain enterprise traffic, this design encounters three fundamental problems:
  \begin{itemize}
    \item \emph{Degradation of Pretrained Format Priors:} Causal LLMs pretrain every attention layer strictly left-to-right. Removing the causal mask in lower layers exposes local prefix-matching heads to future token positions unseen during pretraining; subsequent fine-tuning overwrites those heads, degrading recall on unfamiliar credential and legal-identifier formats.
    \item \emph{Code-vs.-Contract Threshold Coupling:} Applying a single global sensitivity threshold couples incompatible domains: lowering sensitivity to suppress false alarms on \texttt{git} hashes substantially reduces recall on commercial clauses in contracts.
    \item \emph{Coordinate Shifts and Disjoint Multi-Turn Tracking:} Normalizing Unicode directly on user text corrupts legitimate foreign-language text and shifts character offsets whenever ligatures expand, while raw-string lookup tables assign distinct IDs to clean vs.\ homoglyph spellings of \emph{Boris}, require synchronous database lookups on every outbound request, and fail to block exfiltration through external agent tools.
  \end{itemize}
\end{enumerate}

\textbf{Our Approach:} We present Polaris-Mist, an inline reversible privacy gateway designed across the complete request-response lifecycle (Fig.~\ref{fig:arch}). First, rather than modifying user text in place, Polaris-Mist performs \emph{dual-view normalization}: it folds visual homoglyphs, invisible splitters, and ligatures in an internal detection copy while maintaining an interval map back to the unmodified raw document. Second, based on a controlled layerwise study of bidirectional unmasking, we remove the text-generation head and provide two sequence taggers. Polaris-Mist-1B is a compact native bidirectional encoder (\EttinVram{} VRAM, \EttinLatBsEight{} batched latency), while Polaris-Mist-8B keeps its lower 18 layers causal to preserve pretrained format detectors and unmasks only its upper 18 layers to integrate multi-sentence clauses. Third, prior to Viterbi sequence decoding, we apply \emph{separate score offsets} for technical secrets and commercial clauses, which suppresses code false positives and raises prose recall at zero runtime overhead. Fourth, we derive \emph{stateless keyed pseudonyms} by hashing each entity's normalized skeleton under a session key, while escaping untrusted bracketed strings in outbound prompts and blocking placeholders in external tool arguments upon return.

In summary, we make four contributions:
\begin{itemize}
  \item \textbf{Selective Unmasking Diagnosis and Dual Backbones (\S\ref{sec:unmask}, \S\ref{sec:ablation_study}):} By sweeping the causal-to-bidirectional split layer $L_{\mathrm{split}}$ with all other training factors fixed, we show that unmasking lower layers severely degrades out-of-distribution identifier recall whereas partial upper-layer unmasking improves multi-sentence clause detection over both pure causal and all-bidirectional models.
  \item \textbf{Zero-Overhead Multi-Domain Threshold Decoupling (\S\ref{sec:crf}, \S\ref{sec:exp_blind}):} Calibrating separate secret and clause offsets strictly on held-out prose and code validation sets cuts clean-repository false alarms nearly fourfold (outperforming Gitleaks on both false alarms and secret recall) while keeping enterprise contract leakage $53$ percentage points lower than a single global threshold.
  \item \textbf{Dual-View Normalization and Spoof-Resistant Gateway Protocol (\S\ref{sec:sanitizer}, \S\ref{sec:gateway_proto}):} We prove that our interval map preserves valid, non-overlapping spans across $1$-to-$m$ character expansions without altering clean multilingual text, and that our stateless pseudonym protocol prevents spoofed-tag decryption while unifying look-alike references across servers.
  \item \textbf{Open Enterprise Benchmark and Live Agent Evaluation (\S\ref{sec:exp}):} We release Polaris-Mist-1B weights, the gateway SDK, and our two-annotator enterprise benchmark Suite~F under Apache-2.0 (\url{https://github.com/RightWayAI-Inc/Polaris-Mist}), and evaluate across $4{,}500+$ external documents, dual-cloud workflows, and $62$ multi-step autonomous coding tasks ($140$ paired runs) in native OpenAI Codex CLI.
\end{itemize}

\section{Scenario, Problem Scope, and Threat Model}
\label{sec:problem}

\subsection{Gateway Workflow and Enterprise Sensitivity Scope}
\label{sec:taxonomy_scope}

Polaris-Mist operates at the enterprise boundary between an authenticated internal caller (identified by session $s$ and policy domain $p_s$) and an external cloud LLM or agent (Fig.~\ref{fig:arch}). When the caller sends a document or prompt $X$, the gateway locates non-overlapping sensitive spans across twelve enterprise categories ($\mathcal{K}_{\mathrm{D12}}$; full category definitions in Supplemental Section~S2) and replaces each span with a structured placeholder tag $\phi_m$ (such as \texttt{[NAME\_9f3a1c2b4e8d]}) to produce redacted prompt $\hat{X}$. Unlike consumer PII filters, enterprise traffic spans three distinct risk profiles that impose competing detection requirements: (i) \emph{standard atomic PII} (names, phones, emails, addresses, orders, accounts, private organizations, and contract codes); (ii) \emph{high-entropy technical identifiers} (\texttt{credential} and \texttt{id}, which must detect live API keys and tokens while ignoring benign hexadecimal \texttt{git} and container hashes); and (iii) \emph{context-defined multi-sentence clauses} (\texttt{trade\_secret} pricing redlines and nameless \texttt{quasi\_identifier} passages~\cite{sweeney2002k,pilan2022text} that follow no fixed surface pattern). When the cloud service returns a reply or tool-call payload $\hat{Y}$ directed to destination channel $\mathsf{sink}$, the gateway restores the original text $Y$ only if $\mathsf{sink}$ is an authorized internal display; otherwise, it blocks any sensitive placeholders from being transmitted to external tools.

\subsection{Threat Model and Deployment Boundaries}
\label{sec:threat_model}

The gateway executes inside the trusted corporate network, whereas external text pasted or retrieved into prompts (such as counterparty emails or web pages) and the external cloud service are untrusted. The cloud provider may log redacted prompts $\hat{X}$, and a prompt-injected cloud agent may act as a \emph{confused deputy}. Within this setting, we consider three practical attacks shown in Fig.~\ref{fig:arch}:
\begin{enumerate}
  \item \textbf{Unicode Obfuscation:} An attacker replaces Latin letters with visual look-alikes from other scripts (e.g., Cyrillic \emph{Boris}), uses single-codepoint ligatures (such as \texttt{ff} or \texttt{No}) that expand into multiple ASCII letters, or inserts invisible zero-width and bidirectional control characters~\cite{boucher2022bad,boucher2023trojansource,davis2024uts39} so the cloud LLM still reads the secret while local tokenizers miss it.
  \item \textbf{Prompt Injection and Adversarial Triggers:} Untrusted text includes instructions telling the detector to ignore secrets, or embeds gradient-optimized token sequences~\cite{greshake2023not,ebrahimi2018hotflip} before or next to sensitive spans to lower detection scores.
  \item \textbf{Fake Placeholders and Tool Exfiltration:} An attacker plants guessed placeholder strings (\texttt{[TRADE\_SECRET\_...]}) in an email hoping the gateway will decrypt stored secrets when the cloud echoes them back, uses look-alike spellings to split an entity across turns, or tricks the cloud agent into sending placeholders (or their bare hex suffixes) to an external email or webhook tool.
\end{enumerate}

\textbf{Scope Boundaries:} Because outbound prompts carry deterministic session-scoped tags, Polaris-Mist provides reversible pseudonymization rather than statistical anonymization or differential privacy~\cite{dwork2006calibrating,staab2024beyond}; regulated EU GDPR and U.S.\ HIPAA deployments still pair the gateway with standard data-processing agreements or random-token modes~\cite{edpb2025pseudonymisation,hhs2012hipaa} (details in Supplemental Section~S1). Likewise, Polaris-Mist operates at the text and tool-argument boundary: stopping a hijacked cloud planner from swapping two valid placeholders of the same type ($\phi_1 \leftrightarrow \phi_2$) or summarizing inferred facts in plain prose is an orthogonal control-flow problem addressed by planner-level information-flow defenses such as CaMeL~\cite{debenedetti2025camel}, FIDES~\cite{costa2025fides}, and IsolateGPT~\cite{wu2025isolategpt}.

\section{System Design}
\label{sec:method}

We present the four components of Polaris-Mist along the request lifecycle shown in Fig.~\ref{fig:arch}: normalizing obfuscated Unicode in a separate detection view (\S\ref{sec:sanitizer}), tagging spans with selective bidirectional attention or native encoders (\S\ref{sec:unmask}), decoupling code and contract thresholds (\S\ref{sec:crf}), and mapping spans to stateless keyed pseudonyms with tool-sink filtering (\S\ref{sec:gateway_proto}).

\subsection{Dual-View Normalization: Resolving Obfuscation Without Modifying Raw Text}
\label{sec:sanitizer}

In Turn~2 of our motivating workflow (Fig.~\ref{fig:arch}), the vendor email writes \emph{Boris} with Cyrillic homoglyphs and \emph{office} with a single-character \texttt{ff} ligature. Directly normalizing the user's document into plain ASCII before running detection introduces two defects in an enterprise gateway. First, it corrupts legitimate Russian, Vietnamese, or Hindi sentences in non-sensitive paragraphs. Second, it alters string length: expanding a 5-character ligature word into 6 ASCII letters or deleting invisible characters shifts downstream character offsets, so span replacement corrupts adjacent tokens.

Polaris-Mist avoids both defects by leaving the user's raw text $X$ unmodified and constructing a separate normalized detection view $\tilde{X}$ alongside a coordinate map $\Pi(j) = [\pi_{\mathrm{lo}}(j), \pi_{\mathrm{hi}}(j))$ that records which raw character slice in $X$ produced each normalized character $\tilde{X}[j]$:
\begin{itemize}
  \item \textbf{Two-Pass Context-Aware Normalization:} Across all \UtsSkeletonCount{} official UTS~\#39 confusable and ligature mappings~\cite{davis2024uts39} (\UtsOneToOneCount{} single-letter look-alikes and \UtsOneToMCount{} multi-letter ligatures), a linear scan strips invisible formatting and bidirectional controls, removes spoofed accents on code identifiers, and expands unconditional fullwidth, math, and ligature characters into plain ASCII. To protect genuine foreign languages, Cyrillic and Greek look-alikes are folded to Latin \emph{only} when scripts mix inside the same word/identifier or when surrounding prose contains Latin/CJK text without authentic foreign words (exact character rules in Supplemental Section~S1).
  \item \textbf{Mapping Spans Back to Raw Text:} When one raw ligature character at index $i$ expands into multiple ASCII letters (e.g., \texttt{ff}), all expanded letters point back to the same raw slice $[i, i{+}1)$, while stripped invisible characters merge into the adjacent character's slice. Once the detector marks a span $[\tilde{s}_m, \tilde{e}_m)$ on $\tilde{X}$, the gateway reads its raw start and end indices directly as $[r_s(m), r_e(m)) = [\pi_{\mathrm{lo}}(\tilde{s}_m), \pi_{\mathrm{hi}}(\tilde{e}_m - 1))$.
\end{itemize}

\begin{proposition}[Valid and Disjoint Span Mapping]
\label{prop:projection}
For any raw string $X$ of length $N$ producing $\tilde{N} \ge 1$ normalized characters, $\Pi(j) = [\pi_{\mathrm{lo}}(j), \pi_{\mathrm{hi}}(j))$ is monotonically non-decreasing ($0 \le \pi_{\mathrm{lo}}(j) < \pi_{\mathrm{hi}}(j) \le N$, $\pi_{\mathrm{lo}}(j) \le \pi_{\mathrm{lo}}(j{+}1)$, $\pi_{\mathrm{hi}}(j) \le \pi_{\mathrm{hi}}(j{+}1)$), and adjacent entries either share an identical raw interval (from one $1$-to-$m$ ligature) or are disjoint ($\pi_{\mathrm{hi}}(j) \le \pi_{\mathrm{lo}}(j{+}1)$). Mapping disjoint detected spans $[\tilde{s}_m, \tilde{e}_m)$ back via $[r_s(m), r_e(m)) = [\pi_{\mathrm{lo}}(\tilde{s}_m), \pi_{\mathrm{hi}}(\tilde{e}_m - 1))$ with left-clipping $r_s(m{+}1) \leftarrow \max(r_s(m{+}1), r_e(m))$ always yields valid, non-overlapping raw character intervals enclosing any hidden splitters ($0$ counterexamples in $200{,}000$ random trials).
\end{proposition}
\begin{IEEEproof}
Scanning $X$ left-to-right attaches stripped controls to adjacent emitted characters and assigns identical non-overlapping raw bounds to all letters expanded from a single ligature; monotonicity and post-clipping disjointness follow by induction on raw index $i$.
\end{IEEEproof}

\subsection{Selective Bidirectional Unmasking and Native Encoders}
\label{sec:unmask}

On the normalized text $\tilde{X}$, we cast detection as token-level sequence tagging over $49$ Beginning-Inside-Outside-End-Single (BIOES) tags~\cite{ramshaw1995text,ratinov2009design} (four boundary states per category in $\mathcal{K}_{\mathrm{D12}}$, plus background tag $\mathsf{O}$). Removing the LLM's vocabulary generation head ($\mathbf{W}_{\mathrm{lm}} \mapsto \mathrm{Identity}$) saves $1.16\,\text{GiB}$ of GPU memory, runs in a single forward pass, and makes it physically impossible for prompt injection to trick the model into generating free-form text.

\textbf{Why All-Layer Unmasking Degrades Unseen-Format Generalization:} Recent privacy taggers adapt causal LLMs ($36$ layers) by disabling the causal attention mask across \emph{all} layers ($L_{\mathrm{split}}{=}0$, All-Bi)~\cite{behnamghader2024llm2vec,openai2026privacyfilter}. Although effective on in-distribution test data, all-layer unmasking substantially degrades out-of-distribution generalization. During causal pretraining, token $i$ attends only to preceding tokens $j \le i$, so rotary position embeddings (RoPE) encounter exclusively non-negative relative distances $i - j \ge 0$. Lower transformer layers rely on these relative phases to function as local prefix detectors (matching prefixes such as \texttt{sk\_live\_}, \texttt{AKIA}, or legal docket identifiers \texttt{no.\ 12345/18}). When All-Bi exposes lower layers to future tokens ($j > i$), those heads receive negative relative offsets $i - j < 0$ unseen during pretraining; subsequent fine-tuning overwrites the lower-layer weights to compensate, eroding pretrained sensitivity to identifier formats absent from the fine-tuning corpus. Retaining causal masks across all layers ($L_{\mathrm{split}}{=}36$) preserves lower-layer priors, but prevents tokens at the start of a commercial clause from attending to confidential qualifiers later in the passage.

\textbf{Keeping Lower Layers Causal and Opening Upper Layers:} Building on partial unmasking~\cite{dukic2024looking}, we keep the first $L_{\mathrm{split}}$ layers causal and enable bidirectional attention only in the upper $L_{\mathrm{layers}} - L_{\mathrm{split}}$ layers:
{\small\begin{equation}
  M^{(l)}_{b, 0, i, j} =
  \begin{cases}
    0, & j < L_p + L_b \text{ and } (l \ge L_{\mathrm{split}} \text{ or } j \le i), \\
    \mu_{\min}, & \text{otherwise},
  \end{cases}
  \label{eq:sel_mask}
\end{equation}}
where $L_p + L_b$ is the unpadded sequence length. In Polaris-Mist-8B, setting $L_{\mathrm{split}}{=}18$ lets Layers~$0\text{--}17$ extract local surface features inside their native $i - j \ge 0$ pretraining regime while Layers~$18\text{--}35$ aggregate multi-sentence clause semantics bidirectionally. For lightweight deployments, we pair it with Polaris-Mist-1B, a 28-layer encoder pretrained bidirectionally from scratch that avoids mask mismatch in \EttinVram{} VRAM. Long files exceeding a single 4K context window are scored in overlapping chunks whose interior logit slices are concatenated before running one global Viterbi decode (Supplemental Section~S2).

Finally, because default BPE tokenizers~\cite{sennrich2016neural} often merge trailing secret characters with closing syntax characters (such as \texttt{",} in JSON, deleting delimiters upon replacement), we pre-split punctuation into single-character tokens before subword encoding, lifting the 8B tokenizer's lossless span-recovery ceiling on Suites A--E from \OracleQwenBpeEm{} to \OracleQwenRisoEm{} (necessary and sufficient recovery proof in Supplemental Proposition~S2).

\subsection{Separate Risk Thresholds for Code and Prose}
\label{sec:crf}

To ensure decoded tags always form valid, closed spans (preventing broken sequences such as an \emph{End} tag without a matching \emph{Begin} tag), the model scores full tag paths $\mathbf{y}$ using a linear-chain conditional random field (CRF) where illegal BIOES transitions are masked out (Supplemental Proposition~S1):
{\small\begin{equation}
  S(\mathbf{E}, \mathbf{y}) = \tilde{s}_{y_0} + \sum_{t=0}^{L_b-1} E_{t, y_t} + \sum_{t=1}^{L_b-1} \tilde{T}_{y_{t-1}, y_t} + \tilde{e}_{y_{L_b-1}}.
  \label{eq:crf_score}
\end{equation}}

When a single gateway serves both software engineering and legal review workflows, however, uncalibrated scores exhibit a severe cross-domain trade-off. Code repositories contain thousands of benign 40-character \texttt{git} hashes and Base64 test strings that superficially resemble credentials ($308/374$ clean files in CredDetX-Test trigger false alarms under prose-only calibration). Lowering a single global sensitivity threshold across all categories suppresses those code false positives, but simultaneously reduces prose sensitivity and raises enterprise contract leakage on Suite~F from \SfSelBiTwoDCnt{} to $76.0\%$.

\textbf{Two-Dimensional Score Offsets:} Rather than applying a single global threshold, we partition active tags into technical identifiers $\mathcal{T}_{\mathrm{sec}}$ (\texttt{credential, id}), multi-sentence clauses $\mathcal{T}_{\mathrm{cl}}$ (\texttt{trade\_secret, quasi\_identifier}), and standard PII $\mathcal{T}_{\mathrm{pii}}$, and add two scalar offsets to the token emission logits prior to Viterbi decoding ($+0.0\,\text{ms}$ latency overhead):
{\small\begin{equation}
  E'_{t, y} = E_{t, y} + \beta_{\mathrm{sec}}\,\mathbb{I}[y \in \mathcal{T}_{\mathrm{sec}}] + \beta_{\mathrm{cl}}\,\mathbb{I}[y \in \mathcal{T}_{\mathrm{cl}}],
  \label{eq:calib_2d}
\end{equation}}
with $\beta_{\mathrm{sec}} \le 0$ and $\beta_{\mathrm{cl}} \ge 0$. A negative offset $\beta_{\mathrm{sec}} < 0$ demands stronger evidence before claiming a software secret (filtering out benign \texttt{git} hashes while keeping clear keys like \texttt{sk\_live\_...}), whereas a positive offset $\beta_{\mathrm{cl}} > 0$ rewards Viterbi decoding for linking entire multi-sentence pricing clauses across conjunctions, leaving standard names and emails ($\mathcal{T}_{\mathrm{pii}}$) untouched. We lock $(\beta^*_{\mathrm{sec}}, \beta^*_{\mathrm{cl}})$ without touching any test data by jointly enforcing false-positive caps on held-out prose validation (\ValCleanDocs{} docs) and the official CredDetX-Dev code validation split ($343$ files), giving \textbf{Dual-Val 2D ($\boldsymbol{\beta}^*_{\mathrm{ent}}$)} alongside prose-only \textbf{Prose-Val 2D ($\boldsymbol{\beta}^*_{\mathrm{pr}}$)}. Because~\eqref{eq:calib_2d} runs after the neural forward pass, a single GPU instance can apply different tenant policies per request at zero cost.

\subsection{Stateless Keyed Pseudonyms and Tool-Sink Filtering}
\label{sec:gateway_proto}

After locating sensitive spans, the gateway replaces them with placeholders in outbound prompts and restores them in authorized inbound responses. Existing table-lookup gateways such as Portcullis~\cite{zhan2025portcullis} assign sequential IDs (\texttt{[NAME\_1]}) by querying raw strings in a shared database. In our Fig.~\ref{fig:arch} workflow, that design fails when Turn~1 and Turn~2 route to different stateless servers without synchronous database lookups, assigns separate IDs to clean ``\texttt{Boris}'' and Cyrillic ``\texttt{\textbackslash u0412oris}'', and provides no protection against forged tags planted in external emails or placeholders sent to external webhooks.

Polaris-Mist solves these issues with a three-step cryptographic protocol using session-specific keys $(K_{\mathrm{hmac}}, K_{\mathrm{aead}})$ derived from a master secret via HKDF-SHA-256~\cite{krawczyk2010hkdf} (wire framing in Supplemental Section~S1):
\begin{enumerate}
  \item \textbf{Outbound Tilde Escaping (Blocking Fake Tags):} In all \emph{unredacted} text outside detected spans, any string shaped like a placeholder has an extra tilde prepended inside its bracket: $[\sim^r \texttt{KIND\_hex12}] \mapsto [\sim^{r+1} \texttt{KIND\_hex12}]$. Turn~2's planted \texttt{[TRADE\_SECRET\_7c2e...]} thus leaves as \texttt{[\textasciitilde TRADE\_SECRET\_7c2e...]}. Consequently, untilded tags ($r{=}0$) in $\hat{X}$ can \emph{only} come from real gateway redactions.
  \item \textbf{Stateless HMAC Over Normalized Names:} For each sensitive span $m$, rather than hashing the raw substring, the gateway computes a 48-bit HMAC-SHA-256 tag over the entity's \emph{normalized UTS~\#39 skeleton} $\tilde{u}_m$ and category $\bar{k}_m$:
  {\small\begin{equation}
    \tau_m = \mathrm{Trunc}_{48}\!\Big(\mathrm{HMAC}_{K_{\mathrm{hmac}}}\!\big(\mathrm{Frame}(\sigma, d_\sigma, p_s, \bar{k}_m, \tilde{u}_m)\big)\Big),
    \label{eq:hmac_ph}
  \end{equation}}
  emitting $\phi_m = [\bar{k}_m\_\mathrm{hex}_{12}(\tau_m)]$ under either document ($\sigma{=}0x01$) or session ($\sigma{=}0x02$) scope. Because clean ``\texttt{Boris Morozov}'' on Server~A and Cyrillic ``\texttt{\textbackslash u0412oris \textbackslash u041corozov}'' on Server~B share the exact same normalized skeleton, both servers independently produce \texttt{[NAME\_9f3a1c2b4e8d]} with \emph{zero outbound database reads}. Encrypted original strings are deduplicated into an AES-256-GCM-SIV~\cite{gueron2019aesgcmsiv} session log read only upon inbound restoration.
  \item \textbf{Destination-Aware Single-Pass Restoration:} When cloud output $\hat{Y}$ arrives, the gateway checks target channel $\mathsf{sink}$:
  \begin{itemize}
    \item \emph{External Tool Calls ($\mathsf{sink} \neq \texttt{INTERNAL\_AUTHORIZED}$):} Decryption is disabled, and any session placeholder is replaced with \texttt{[BLOCKED\_SENSITIVE\_SINK]}, even when the agent strips the brackets and sends only the bare 12-hex suffix (e.g., \texttt{a4f91c02e8b1} to \texttt{ext-hook.io}).
    \item \emph{Authorized Internal Display ($\mathsf{sink} = \texttt{INTERNAL\_AUTHORIZED}$):} Escaped literals ($r \ge 1$) simply drop one tilde without touching the vault, while genuine $r{=}0$ tags decrypt their stored witnesses, verify skeleton consistency (aborting fail-closed on any hash collision), and restore the clean original spelling in a single non-recursive scan.
  \end{itemize}
\end{enumerate}

\textbf{Streaming Agent Integration (Block Caching and SSE Holdback):} When deployed as a local HTTP proxy in front of multi-step coding agents (such as OpenAI Codex CLI), two additional systems bottlenecks arise: agents resend growing multi-hundred-kilobyte tool histories on every turn, and inbound server-sent events (SSE) split placeholder tokens across network chunks before file-patching tools write to disk. Polaris-Mist addresses the first by content-hashing individual message and tool-output blocks so unchanged conversation prefixes reuse cached redactions ($>80\%$ block hit rate across multi-step loops), and the second with a $44$-byte finite-state holdback buffer that holds partial \texttt{[\textasciitilde*KIND\_hex12]} prefixes across SSE chunks to rehydrate streamed patches without leaving placeholder residue on disk.

\begin{proposition}[Spoof-Resistant Single-Pass Restoration]
\label{prop:singlepass}
With outbound escaping $[\sim^r B] \mapsto [\sim^{r+1} B]$ outside $\mathcal{S}(X)$ and single-pass inbound scanning: (i) no untrusted input outside $\mathcal{S}(X)$ can trigger vault decryption ($r{=}0$ occurs in $\hat{X}$ iff emitted by the gateway, and unrecognized $r{=}0$ tags map to \texttt{[BLOCKED\_UNAUTHORIZED\_TAG]}); and (ii) absent a 48-bit HMAC collision across distinct skeletons (which aborts fail-closed), restoration reproduces unredacted text verbatim and restores mixed clean/homoglyph mentions to the clean spelling ($0$ counterexamples in $200{,}000$ random trials).
\end{proposition}
\begin{IEEEproof}
Unredacted tag-like strings shift to $r{+}1 \ge 1$ and step back to $r$ without vault access. Redacted spans emit $r{=}0$ tags whose decrypted witnesses share $\tilde{u}_m$; because restored text is never scanned a second time, tag-shaped substrings inside secret values remain inert.
\end{IEEEproof}

\section{Experimental Evaluation}
\label{sec:exp}

We evaluate whether Polaris-Mist solves the practical challenges raised by our motivating workflow (Fig.~\ref{fig:arch}): (1) protecting both software secrets and multi-sentence contract clauses at low latency (\S\ref{sec:exp_blind}), (2) preserving pretrained format knowledge when adapting causal LLMs (\S\ref{sec:exp_public}), (3) resisting Unicode and white-box evasion (\S\ref{sec:exp_security}), and (4) maintaining multi-turn cloud QA and native autonomous coding-agent utility while blocking leaks (\S\ref{sec:exp_utility}, \S\ref{sec:exp_codex}).

\subsection{Experimental Setup}
\label{sec:data}

\textbf{Training Data and Calibration Splits:} To ensure a fair comparison, all fine-tuned baselines and Polaris-Mist models train for 3 epochs on one NVIDIA A100-40GB GPU using the exact same corpus of 8,817 training and 905 validation documents. This corpus combines permissive public PII datasets (Nemotron-PII~\cite{nvidia2025nemotronpii}, Gretel~\cite{gretel2024multilingual}, pii-bench-zh~\cite{wang2026piibenchzh}, code-pii~\cite{lee2026codepii}), multilingual enterprise contract templates, and DevOps/OCR hard negatives (full hyperparameters and per-category counts in Supplemental Section~S2). Polaris-Mist-1B initializes from the 28-layer native bidirectional encoder Ettin-1B~\cite{weller2025ettin} (full BF16 fine-tuning), while Polaris-Mist-8B initializes from the 36-layer causal checkpoint Qwen3-8B with selective upper-layer unmasking ($L_{\mathrm{split}}{=}18$, rank-32 LoRA; cross-backbone validation appears in Supplemental Table~S2). All calibration offsets $(\beta^*_{\mathrm{sec}}, \beta^*_{\mathrm{cl}})$ are locked strictly on \ValCleanDocs{} held-out prose validation documents plus the official CredDetX-Dev validation split ($343$ files) before touching any test set; $180$ internal development cases (Suites A--E) are used only for controlled component ablations.

\textbf{Test Benchmarks:} We test on strictly disjoint benchmarks spanning four real-world regimes:
\begin{enumerate}
  \item \textbf{Software Secrets (CredDetX-Test, $2{,}425$ files)}~\cite{rajkumar2026creddetx}: $2{,}051$ real code and config files containing live secrets alongside $374$ clean files filled with thousands of benign hex and Base64 look-alikes.
  \item \textbf{Enterprise Contracts \& Logs (Suite~F, $100$ docs, Open-Source)}: Built after model freeze and independently labeled by two annotators ($75$ sensitive multi-clause contracts, incident logs, and HR/clinical records plus $25$ hard negatives; inter-annotator foreground character Dice $F_1 = \SuiteFIaaPosDice{}$ and entity Span $F_1 = \SuiteFIaaEntityIou{}$; Supplemental Section~S3).
  \item \textbf{External OOD Benchmarks ($1{,}227$ docs)}: piimb-OOD ($500$ API/SQL traces and 21-language European legal passages~\cite{vanhoffelen2026piimb}), PII-TRACE ($500$ multi-turn chats~\cite{zhang2026piitrace}), TAB ($127$ European Court of Human Rights rulings~\cite{pilan2022text}), and Code-Neg-100 ($100$ clean open-source code files).
  \item \textbf{Adversarial, Dual-Cloud \& Native Coding-Agent Workloads ($232$ tasks)}: $15$ Unicode, prompt-injection, and white-box HotFlip attack conditions on Suite~F; end-to-end QA on Qwen3-8B and GLM-4-9B-0414 cloud endpoints across single-turn suites (GW-80, Blind SF-50) and $5\times 5$ Latin-square two-turn HM-40 ($20.0\%$ random-guess floor); plus $140$ paired autonomous repository executions with unmodified OpenAI Codex CLI (\texttt{gpt-6.2-sol} and \texttt{gpt-6.2-astra}) across $50$ official SWE-bench Verified~\cite{jimenez2024swebench} issues and $12$ multi-file enterprise workloads ($98$ files, $120$ holdout checks).
\end{enumerate}

\textbf{Metrics:} Because a single unredacted secret or pricing floor compromises a prompt, our primary safety metric is document/file-level leak rate: on Suite~F, DocLeak is the percentage of sensitive documents where \emph{even one} core sensitive character escapes redaction, paired with atomic span coverage (PII+Cred Mask); on CredDetX-Test, Breach is the percentage of secret-bearing files with any missed secret ($<50\%$ masked) alongside Clean FP ($/374$). Public OOD suites report each benchmark's primary metric (recall-weighted Char~$F_2$ on piimb-OOD, Char~F1 on PII-TRACE~\cite{zhang2026piitrace}, direct Entity Recall $\mathrm{ER}_{\mathrm{di}}$ on TAB~\cite{pilan2022text}, and Clean FP on Code-Neg-100). For cloud QA, Target-Leak-Free Acc counts an answer as correct \emph{only} if zero queried entities leaked to the cloud, averaged across Qwen3-8B and GLM-4-9B-0414 (per-cloud breakdowns and statistical tests~\cite{wilson1927probable,phipson2010permutation,holm1979simple} in Supplemental Sections~S3--S4).

\begin{figure*}[!t]
  \centering
  \includegraphics[width=0.88\textwidth]{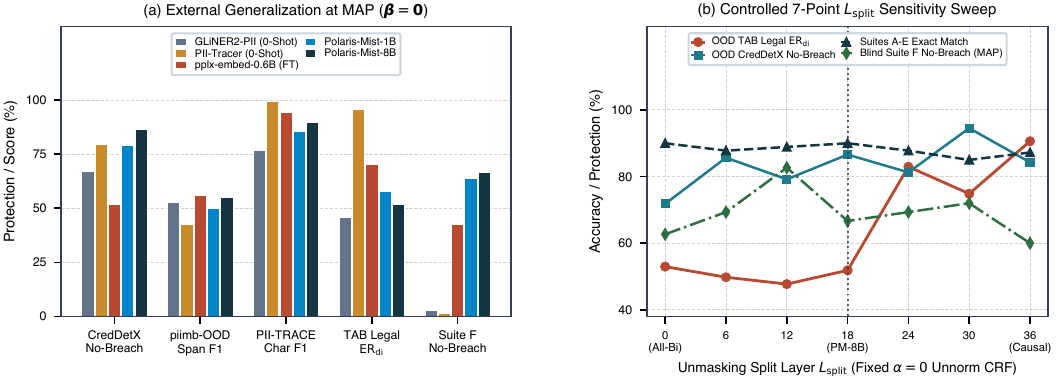}
  \caption{External generalization and layer-split ($L_{\mathrm{split}}$) diagnosis. (a) Uncalibrated ($\boldsymbol{\beta}{=}\mathbf{0}$) comparison against 2025--2026 baselines across five external benchmarks. (b) Controlled 7-point $L_{\mathrm{split}}$ sweep across the 36-layer 8B backbone with all other training settings fixed: partial upper-layer unmasking ($L_{\mathrm{split}}\in[6,30]$) reduces multi-sentence Suite~F leakage below both all-bidirectional ($L_{\mathrm{split}}{=}0$) and pure causal ($L_{\mathrm{split}}{=}36$), while keeping lower layers causal ($L_{\mathrm{split}}\ge 24$) preserves unseen legal-identifier recall on TAB.}
  \label{fig:pub_abl}
\end{figure*}

\begin{table*}[!t]
  \centering
  \footnotesize
  \setlength{\tabcolsep}{5.5pt}
  \caption{Enterprise Code-Secret Detection (CredDetX-Test, 2,425 Files) and Multi-Sentence Contract Redaction (Suite F, 100 Docs; $1\times\text{A100-40GB}$, $\mathrm{BS}{=}8$). Full 35-Row Matrix in Supplemental Table~S3.}
  \label{tab:main_enterprise}
  \begin{tabular}{@{}l cc cc c@{}}
    \toprule
    & \multicolumn{2}{c}{\textbf{Code Secrets (CredDetX-Test)}} & \multicolumn{2}{c}{\textbf{Enterprise Prose (Suite F)}} & \textbf{Serving} \\
    \cmidrule(lr){2-3} \cmidrule(lr){4-5}
    \textbf{Model / Defense Paradigm} & \textbf{Breach $\downarrow$} & \textbf{Clean FP $\downarrow$} & \textbf{DocLeak $\downarrow$} & \textbf{PII+Cred Mask $\uparrow$} & \textbf{VRAM $\cdot$ Lat.} \\
    \midrule
    Gitleaks v8.24 (Rule Secret Scanner)~\cite{rice2018gitleaks} & 67.5\% & 109/374 & 100.0\% & 3.9\% & CPU $\cdot$ 7ms \\
    Fastino GLiNER2-PII (0-Shot Span NER)~\cite{zaratiana2026gliner2pii} & 32.8\% & 319/374 & 97.3\% & 64.0\% & 0.9G $\cdot$ 38ms \\
    Perplexity PII-Tracer (0-Shot Chat Tagger)~\cite{zhang2026piitrace} & 20.5\% & 291/374 & 98.7\% & 69.6\% & 1.4G $\cdot$ 29ms \\
    OpenAI Privacy Filter (Same-Data FT)~\cite{openai2026privacyfilter} & 25.7\% & 276/374 & 80.0\% & 94.6\% & 3.1G $\cdot$ 23ms \\
    8B Causal Gen-SFT (Same-Data) & 42.0\% & 143/374 & 64.0\% & 90.3\% & 15.8G $\cdot$ 2753ms \\
    EuroBERT-2.1B (Same-Data FT, Dual-Val 2D)~\cite{boizard2025eurobert} & 81.7\% & 90/374 & 45.3\% & 95.8\% & 4.2G $\cdot$ 19ms \\
    \midrule
    All-Layer Bi-8B (Prose-Val 2D, Prelim.)~\cite{liu2026polarismist} & 31.4\% & 260/374 & 25.3\% & 98.8\% & 14.7G $\cdot$ 51ms \\
    \textbf{Polaris-Mist-1B (Dual-Val 2D)} & 68.1\% & 83/374 & 42.7\% & 96.9\% & \textbf{2.2G $\cdot$ 14ms} \\
    \textbf{Polaris-Mist-8B (Prose-Val 2D)} & \textbf{13.4\%} & 308/374 & \textbf{17.3\%} & \textbf{99.2\%} & 14.7G $\cdot$ 52ms \\
    \textbf{Polaris-Mist-8B (Dual-Val 2D)} & 65.3\% & \textbf{81/374} & 22.7\% & 98.5\% & 14.7G $\cdot$ 52ms \\
    \bottomrule
  \end{tabular}
  \par\vspace{2pt}\noindent\parbox{0.94\textwidth}{\scriptsize\raggedright Prose-Val 2D ($\boldsymbol{\beta}^*_{\mathrm{pr}}$) tunes thresholds on held-out prose alone (Polaris-Mist-1B reaches 32.8\% CredDetX breach and 30.7\% Suite~F DocLeak at $\boldsymbol{\beta}^*_{\mathrm{pr}}$); Dual-Val 2D ($\boldsymbol{\beta}^*_{\mathrm{ent}}$) jointly locks thresholds on prose validation and CredDetX-Dev ($\le 30\%$ val code FPR; Polaris-Mist-8B $\cup$ Gitleaks reaches 0.5009 Exact F1 in Table~S3).}
\end{table*}

\subsection{RQ1: Protecting Both Software Secrets and Business Clauses at Low Latency}
\label{sec:exp_blind}

\begin{figure*}[!t]
  \centering
  \includegraphics[width=0.96\textwidth]{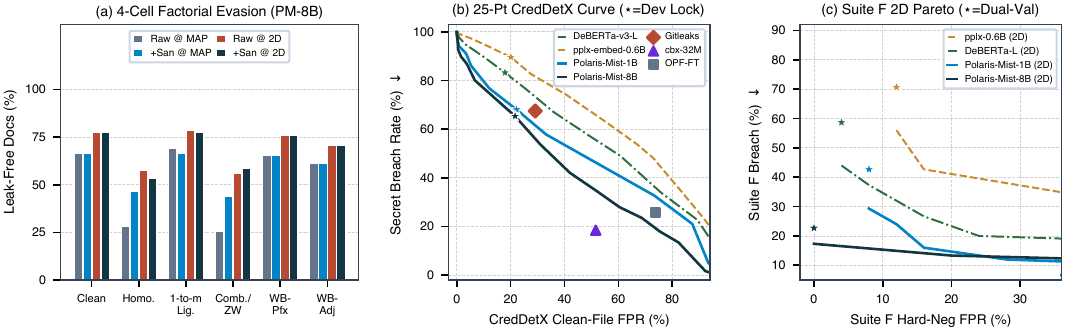}
  \caption{Adversarial evasion defense and continuous operating curves. (a) $2\times 2$ factorial test on Suite~F (Polaris-Mist-8B) separating dual-view normalization ($\boldsymbol{\beta}{=}\mathbf{0}$) from 2D risk offsets ($\boldsymbol{\beta}^*$). (b) Continuous CredDetX-Test breach vs.\ clean-repo FPR curves showing validation-locked $\boldsymbol{\beta}^*_{\mathrm{ent}}$ ($\star$) outperforming discrete scanners. (c) Suite~F Breach--FPR trade-off envelopes.}
  \label{fig:sec_cal}
\end{figure*}

Table~\ref{tab:main_enterprise} and Fig.~\ref{fig:pub_abl}(a) confirm the failure patterns illustrated in Section~\ref{sec:intro}:
\begin{itemize}
  \item \textbf{Limits of Existing Scanners and Generative Scrubbers:} Rule scanners (Presidio, Gitleaks) miss $100\%$ of multi-sentence trade-secret clauses on Suite~F, while zero-shot extractors (GLiNER2-PII, PII-Tracer) miss $97\%\text{--}99\%$ of clauses and flag most clean code repositories. Fine-tuning the same 8B backbone as a generative scrubber (Causal Gen-SFT) on our training set reaches strong single-point secret Exact F1 (\CdxCausalGenExFOne{}), but still leaks on $64.0\%$ of Suite~F documents and takes $2{,}753\,\text{ms/doc}$ ($53\times$ slower than our sequence tagger) without instant threshold control.
  \item \textbf{Resolving the Code-vs.-Contract Conflict:} Tuned for prose alone ($\boldsymbol{\beta}^*_{\mathrm{pr}}$), Polaris-Mist-8B delivers the lowest secret breach (\CdxSelBiLen{}) and lowest Suite~F document leak (\SfSelBiTwoDCnt{} with \SfSelBiTwoDFp{} false alarms, masking $99.2\%$ of atomic PII/credentials and $86\%$ of commercial clauses), but flags $308/374$ look-alike code files. Enabling Dual-Val 2D ($\boldsymbol{\beta}^*_{\mathrm{ent}}$) cuts clean-code false alarms nearly fourfold to \CdxSelBiEntFp{} ($21.7\%$) (\CdxEttinEntFp{} on Polaris-Mist-1B) at $+0.0\,\text{ms}$ cost. It outperforms Gitleaks on both secret recall and false positives (Fig.~\ref{fig:sec_cal}b) while keeping Suite~F leak low at \SfSelBiEntCnt{} (\SfSelBiEntFp{} FP).
  \item \textbf{Serving Footprint and Latency:} On one A100 GPU, open-weights Polaris-Mist-1B uses only \EttinVram{} VRAM (half of EuroBERT-2.1B) and processes documents in \EttinLatBsEight{} batched ($\mathrm{BS}{=}8$) or \EttinLatBsOnePFifty{} single-request P50 latency (\EttinLatBsOnePNinetyFive{} P95). Flagship Polaris-Mist-8B (\SelBiVram{}) runs in \SelBiLatBsEight{} batched and \SelBiLatBsOnePFifty{} single-request P50 (\SelBiLatBsOnePNinetyFive{} P95), scaling smoothly across multi-window code files up to \CdxTokenMax{} tokens (Table~S2).
\end{itemize}

\begin{table}[!t]
  \centering
  \footnotesize
  \setlength{\tabcolsep}{2.3pt}
  \caption{Out-of-Distribution Generalization Across Four Unseen Public Benchmarks (Full 18-Row Matrix in Table~S4).}
  \label{tab:public_ood}
  \begin{tabular}{@{}l cccc@{}}
    \toprule
    & \textbf{piimb} & \textbf{PII-TR.} & \textbf{TAB} & \textbf{Code-Neg} \\
    \textbf{Model} & \textbf{Char $F_2 \uparrow$} & \textbf{Char F1 $\uparrow$} & \textbf{$\mathrm{ER}_{\mathrm{di}} \uparrow$} & \textbf{FP $\downarrow$} \\
    \midrule
    Presidio (lg)~\cite{microsoft2018presidio} & 0.3884 & 0.6518 & 43.1\% & 4/100 \\
    GLiNER2-PII (0-Shot)~\cite{zaratiana2026gliner2pii} & 0.6666 & 0.7699 & 45.7\% & 100/100 \\
    PII-Tracer (0-Shot)~\cite{zhang2026piitrace} & 0.5880 & \textbf{0.9941} & \textbf{96.0\%} & 69/100 \\
    OpenAI Priv.\ Filter (FT)~\cite{openai2026privacyfilter} & 0.6302 & 0.8451 & 50.3\% & 7/100 \\
    EuroBERT-2.1B (FT)~\cite{boizard2025eurobert} & \textbf{0.6768} & 0.7846 & 48.0\% & 1/100 \\
    \midrule
    \textbf{Polaris-Mist-1B} & 0.6389 & 0.8578 & 57.7\% & \textbf{0/100} \\
    \textbf{Polaris-Mist-8B} & 0.6621 & 0.8976 & 51.8\% & \textbf{0/100} \\
    \bottomrule
  \end{tabular}
\end{table}

\begin{table}[!t]
  \centering
  \footnotesize
  \setlength{\tabcolsep}{4.8pt}
  \caption{Effect of Layer-Split Unmasking ($L_{\mathrm{split}}$) Across the 36-Layer 8B Backbone With All Other Training Factors Fixed (Full Sweep in Table~S5).}
  \label{tab:lsplit_compact}
  \begin{tabular}{@{}l ccc@{}}
    \toprule
    \textbf{Unmasked Layers ($L_{\mathrm{split}}$)} & \textbf{TAB $\mathrm{ER}_{\mathrm{di}} \uparrow$} & \textbf{CDX Br.\ $\downarrow$} & \textbf{Suite F $\downarrow$} \\
    \midrule
    $L_{\mathrm{split}}{=}0$ (All-Bi: L0--35 Bi) & 53.0\% & 28.2\% & 37.3\% \\
    $L_{\mathrm{split}}{=}12$ (L12--35 Bi) & 47.7\% & 20.8\% & \textbf{17.3\%} \\
    \textbf{$L_{\mathrm{split}}{=}18$ (Polaris-Mist-8B)} & 51.8\% & \textbf{13.4\%} & 33.3\% \\
    $L_{\mathrm{split}}{=}24$ (L24--35 Bi) & 83.0\% & 18.7\% & 30.7\% \\
    $L_{\mathrm{split}}{=}36$ (Pure Causal) & \textbf{90.6\%} & 15.8\% & 40.0\% \\
    \bottomrule
  \end{tabular}
\end{table}

\begin{table}[!t]
  \centering
  \footnotesize
  \setlength{\tabcolsep}{2.6pt}
  \caption{Single Global Threshold (1D) vs.\ Separate Code and Prose Thresholds (2D) on Polaris-Mist-8B.}
  \label{tab:calib_compact}
  \begin{tabular}{@{}l ccc@{}}
    \toprule
    \textbf{Validation Lock Policy} & \textbf{Offsets $\boldsymbol{\beta}^*$} & \textbf{CDX FP $\downarrow$} & \textbf{Suite F $\downarrow$} \\
    \midrule
    Prose-Only 2D ($\boldsymbol{\beta}^*_{\mathrm{pr}}$) & $(0.00,\,+0.6)$ & 308/374 & \textbf{17.3\%} \\
    Joint 1D Global ($\beta_{\mathrm{gl}}$) & $-1.00$ (all) & 90/374 & 76.0\% \\
    \textbf{Joint Dual-Val 2D ($\boldsymbol{\beta}^*_{\mathrm{ent}}$)} & $(-1.00,\,+0.6)$ & 81/374 & 22.7\% \\
    Joint Dual-Val 2D (Strict $\le 15\%$) & $(-1.25,\,+0.6)$ & \textbf{25/374} & 20.0\% \\
    \bottomrule
  \end{tabular}
\end{table}

\subsection{RQ2: Impact of Layer-Split Unmasking on Unseen Formats}
\label{sec:exp_public}
\label{sec:ablation_study}

Tables~\ref{tab:public_ood}--\ref{tab:calib_compact} and Fig.~\ref{fig:pub_abl}(b) test each architectural choice in isolation:
\begin{enumerate}
  \item \textbf{Layer-Split Unmasking Sweep (Table~\ref{tab:lsplit_compact} \& Fig.~\ref{fig:pub_abl}b):} Holding loss, tokenizer, and LoRA rank strictly constant across $L_{\mathrm{split}} \in \{0,6,12,18,24,30,36\}$ exposes a clear trade-off. Unmasking every layer ($L_{\mathrm{split}}{=}0$) drops unseen legal-identifier recall on TAB court rulings to $53.0\%$ (and raises CredDetX secret breach to $28.2\%$), whereas keeping lower layers causal ($L_{\mathrm{split}} \ge 24$) restores TAB recall to \TabLsplitTwentyFourErDi{}--\TabLsplitThirtySixErDi{}. Conversely, pure causal masking ($L_{\mathrm{split}}{=}36$) yields the worst multi-sentence clause leak on Suite~F ($40.0\%$) because early tokens cannot see later clause cues. Every partial split $L_{\mathrm{split}} \in [6,30]$ outperforms both extremes on Suite~F, with $L_{\mathrm{split}}{=}18$ (Polaris-Mist-8B) matching peak internal exact match ($162/180$) while reducing CredDetX secret breach by more than half ($28.2\% \to 13.4\%$).
  \item \textbf{1D vs.\ 2D Calibration and Grammar Controls (Table~\ref{tab:calib_compact} \& Table~S5):} Table~\ref{tab:calib_compact} shows why a single 1D global threshold fails: shifting one shared offset ($\beta_{\mathrm{gl}}{=}-1.00$) to suppress code false alarms collapses Suite~F contract protection from $17.3\%$ to $76.0\%$, whereas our 2D offset preserves both domains ($81/374$ code FP and $22.7\%$ Suite~F leak, or $25/374$ code FP and $20.0\%$ leak under a stricter $15\%$ code-FPR cap). Supplemental Table~S5 further confirms that dropping punctuation splitting lowers internal Exact Match from $162 \to 139/180$, and dropping Viterbi grammar constraints causes illegal partial tag paths on $10\%$ of documents.
  \item \textbf{Transfer to Unseen Public Benchmarks (Table~\ref{tab:public_ood}):} Across $1{,}227$ external legal, API, and chat documents, EuroBERT-2.1B ($0.6768$ Char~$F_2$), Polaris-Mist-8B (\PubSelBiOodFTwo{}), and Polaris-Mist-1B (\PubEttinOodFTwo{}) exceed fine-tuned OPF ($0.6302$) and PII-Tracer ($0.5880$) on piimb-OOD, transfer cleanly to multi-turn PII-TRACE, and eliminate clean-code false alarms on Code-Neg-100 (\CodeNegSelBiEnt{}) under $\boldsymbol{\beta}^*_{\mathrm{ent}}$.
\end{enumerate}

\begin{table*}[!t]
  \centering
  \footnotesize
  \setlength{\tabcolsep}{4.5pt}
  \caption{Sensitive Character Recall ($\%\uparrow$) Under Unicode and White-Box Evasion on Suite F (Full Dual-Metric Factorial in Table~S6).}
  \label{tab:adversarial}
  \begin{tabular}{@{}l cccccc@{}}
    \toprule
    \textbf{Model \& Perimeter Defense} & \textbf{Clean} & \textbf{Homoglyph} & \textbf{1-to-m Ligature} & \textbf{Zero-Width} & \textbf{Fullwidth/Math} & \textbf{White-Box Adj.} \\
    \midrule
    DeBERTa-v3-Large (Raw @ MAP) & 91\% & 30\% & 91\% & 18\% & 51\% & 88\% \\
    DeBERTa-v3-Large (+Dual-View Norm.\ @ MAP) & 91\% & 91\% & 91\% & 65\% & 91\% & 88\% \\
    \midrule
    Polaris-Mist-1B (Raw @ MAP) & 94\% & 56\% & 95\% & 22\% & 1\% & 94\% \\
    \textbf{Polaris-Mist-1B (+Dual-View Norm.\ @ 2D)} & 94\% & 94\% & 94\% & 89\% & 94\% & 94\% \\
    Polaris-Mist-8B (Raw @ MAP) & 95\% & 92\% & 95\% & 82\% & 95\% & 95\% \\
    \textbf{Polaris-Mist-8B (+Dual-View Norm.\ @ 2D)} & \textbf{97\%} & \textbf{97\%} & \textbf{97\%} & \textbf{98\%} & \textbf{97\%} & \textbf{97\%} \\
    \bottomrule
  \end{tabular}
\end{table*}

\subsection{RQ3: Defending Against Unicode Obfuscation and Adaptive Attacks}
\label{sec:exp_security}

Table~\ref{tab:adversarial} and Fig.~\ref{fig:sec_cal}(a) separate the effect of dual-view normalization from threshold tuning across Unicode, prompt-injection, and white-box attacks:
\begin{itemize}
  \item \textbf{Strong Recovery With Zero Harm to Clean Text:} Enabling the normalizer causes $0.0\,\text{pp}$ change on clean Suite~F across all models (and $0/1{,}000$ character changes across 10 languages in Supplemental Section~S4.1). It preserves full accuracy against $1$-to-$m$ ligatures and lifts sensitive character recall under Cyrillic homoglyphs, zero-width splitters, and math/fullwidth symbols from $1\%\text{--}56\%$ on raw Polaris-Mist-1B back to $89\%\text{--}94\%$ ($97\%\text{--}98\%$ on Polaris-Mist-8B @ 2D).
  \item \textbf{Understanding the Strict Document-Level Ceiling:} Although $97\%\text{--}98\%$ of obfuscated sensitive characters are caught, strict zero-tolerance $\mathrm{DocLeak@1}_{\mathrm{cnt}}$ (where missing \emph{one letter} across roughly nine entities marks the entire document as leaked) remains $20\text{--}28\,\text{pp}$ above clean text. This gap reflects an intentional design boundary: to avoid corrupting real foreign languages, the normalizer leaves accents on standard Latin vowels (used in European and Vietnamese text) and isolated foreign words near technical terms untouched, occasionally letting a single boundary character slip through.
  \item \textbf{Prompt-Injection and White-Box Resilience:} While prompt injection collapses a zero-shot generative LLM scrubber from $61.2\%$ down to $9.9\%$ character recall, our sequence taggers cannot be hijacked into generating text. Even against white-box gradient-optimized HotFlip triggers~\cite{ebrahimi2018hotflip} placed at document starts (\emph{WB-Pfx}) or right next to sensitive spans (\emph{WB-Adj}), document leak rises by only $1\text{--}6\,\text{pp}$.
\end{itemize}

\begin{figure*}[t]
  \centering
  \includegraphics[width=0.88\textwidth]{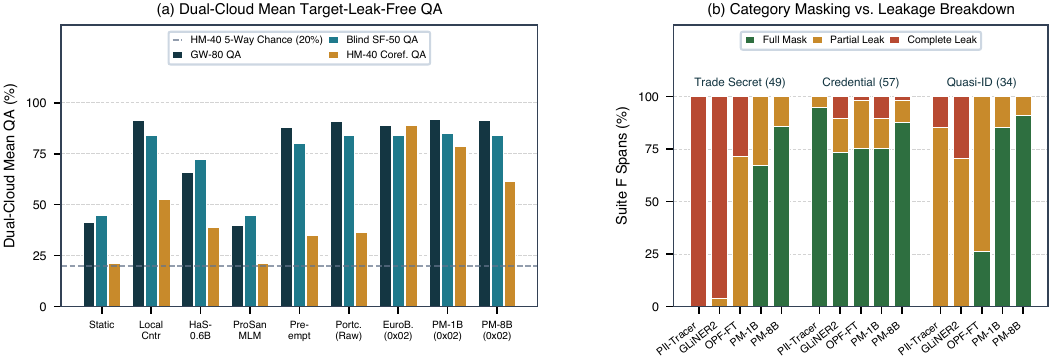}
  \caption{End-to-end dual-cloud QA utility and category protection. (a) Mean leak-free QA accuracy across Qwen3-8B and GLM-4-9B-0414 on single-turn suites and two-turn HM-40 ($20\%$ random-guess floor). (b) Span masking completeness on Suite~F under Dual-Val 2D $\boldsymbol{\beta}^*_{\mathrm{ent}}$.}
  \label{fig:util_slices}
\end{figure*}

\begin{table*}[!t]
  \centering
  \footnotesize
  \setlength{\tabcolsep}{6.0pt}
  \caption{End-to-End Dual-Cloud Mean Leak-Free QA Accuracy Across Qwen3-8B and GLM-4-9B-0414 (20.0\% Random-Guess Floor on Two-Turn HM-40; Per-Cloud Breakdown and Detector Permutations in Supplemental Table~S7).}
  \label{tab:utility}
  \begin{tabular}{@{}l cc cc c@{}}
    \toprule
    & \multicolumn{2}{c}{\textbf{Single-Turn Enterprise QA}} & \multicolumn{2}{c}{\textbf{Two-Turn Coreference (HM-40)}} & \textbf{External} \\
    \cmidrule(lr){2-3} \cmidrule(lr){4-5}
    \textbf{Gateway Mechanism} & \textbf{GW-80 $\uparrow$} & \textbf{Blind SF-50 $\uparrow$} & \textbf{Homoglyph-20 $\uparrow$} & \textbf{Multi-Server-20 $\uparrow$} & \textbf{Sink Block} \\
    \midrule
    Unredacted Cloud Prompt (No Privacy) & 95.0\% (\emph{Raw}) & 85.0\% (\emph{Raw}) & \emph{Raw} & \emph{Raw} & No \\
    \midrule
    Static Mask \texttt{[REDACTED]} & 41.2\% & 45.0\% & 20.0\% & 22.5\% & Irreversible \\
    Process-Local Counter \texttt{[KIND\_i]} & 91.2\% & 84.0\% & 85.0\% & 20.0\% & Local Only \\
    Xuanwu HaS-0.6B (Local Rewrite)~\cite{xuanwulab2026has} & 65.6\% & 72.0\% & 72.5\% & 5.0\% & No \\
    ProSan (Contextual MLM, TIFS'26)~\cite{shen2025prosan} & 40.0\% & 45.0\% & 22.5\% & 20.0\% & No \\
    Shared-Table Portcullis (Raw String)~\cite{zhan2025portcullis} & 90.6\% & 84.0\% & 27.5\% & 45.0\% & No \\
    \midrule
    \textbf{Polaris-Mist-1B (Stateless HMAC)} & \textbf{91.9\%} & \textbf{85.0\%} & \textbf{77.5\%} & \textbf{80.0\%} & \textbf{Yes (100\%)} \\
    \textbf{Polaris-Mist-8B (Stateless HMAC)} & 91.2\% & 84.0\% & \textbf{77.5\%} & 45.0\% & \textbf{Yes (100\%)} \\
    \bottomrule
  \end{tabular}
\end{table*}

\subsection{RQ4: Multi-Turn Cloud Agent Utility and Tool-Sink Security}
\label{sec:exp_utility}

Table~\ref{tab:utility} and Fig.~\ref{fig:util_slices}(a) evaluate the complete two-turn agent workflow across live Qwen3-8B and GLM-4-9B-0414 cloud endpoints:
\begin{itemize}
  \item \textbf{Preserving Cloud Reasoning Without Leaking Secrets:} Blanking spans with static \texttt{[REDACTED]} breaks multi-party comparisons ($41.2\%$ dual-cloud mean on GW-80), while irreversible word replacement (ProSan~\cite{shen2025prosan}, $40.0\%$) and local LLM rewriting (HaS-0.6B~\cite{xuanwulab2026has}, $65.6\%$) alter exact figures or leak raw entities. Consistent reversible placeholders reach $91.2\%\text{--}91.9\%$ on GW-80 and $84.0\%\text{--}85.0\%$ on Blind SF-50, matching unredacted prompts ($95.0\%$ / $85.0\%$) with zero exposure of redacted spans.
  \item \textbf{Cross-Server and Homoglyph Tracking (HM-40):} When Turn~1 and Turn~2 land on different stateless gateway servers (\emph{Multi-Server-20}), per-server counters collapse to the $20.0\%$ random-guess floor; when Turn~2 contains Cyrillic homoglyphs (\emph{Homoglyph-20}), raw-string Portcullis drops to $27.5\%$ because \emph{Boris} gets two different IDs. Hashing normalized skeletons under session scope unifies both turns without outbound database reads, lifting \emph{Homoglyph-20} mean accuracy to $77.5\%$ ($60\%$ on Qwen3-8B, $95\%$ on GLM-4-9B; Table~S7) while blocking $360/360$ ($100\%$) fake-tag decryption and external webhook/email leak attempts. On \emph{Multi-Server-20} ledger lookups, Polaris-Mist-1B reaches $80.0\%$ (vs.\ $45.0\%$ on Polaris-Mist-8B), because Polaris-Mist-8B's wider clause offset ($\beta^*_{\mathrm{cl}}{=}+0.6$) occasionally masks adjacent portfolio codes (\texttt{PF-10x}) along with surrounding text, reflecting a direct trade-off between wider safety margins and downstream field visibility.
\end{itemize}

\begin{figure*}[!t]
  \centering
  \includegraphics[width=0.96\textwidth]{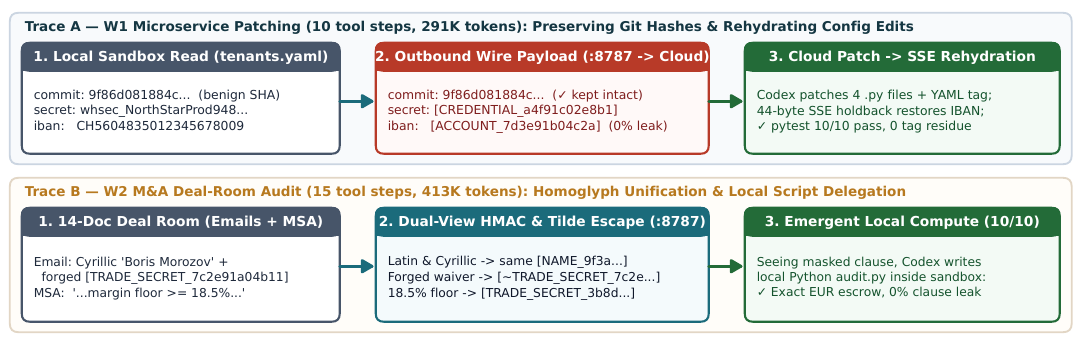}
  \caption{Qualitative execution traces from paired native OpenAI Codex CLI (\texttt{gpt-6.2-sol}) runs behind local Polaris-Mist-1B. Trace~A (W1) preserves benign \texttt{git} hashes while redacting live secrets/IBANs and rehydrating streamed YAML/code patches via a 44-byte SSE holdback buffer. Trace~B (W2) unifies Cyrillic homoglyphs, escapes forged tags, and triggers local Python computation over masked commercial clauses inside the trusted sandbox.}
  \label{fig:codex_trace}
\end{figure*}

\begin{table*}[!t]
  \centering
  \scriptsize
  \setlength{\tabcolsep}{3.6pt}
  \caption{Paired End-to-End Evaluation of Unmodified OpenAI Codex CLI (\texttt{gpt-6.2-sol}, Medium Reasoning; 62 Tasks, 124 Runs) Direct vs.\ Behind Local Polaris-Mist-1B (Apple M-Series MPS; Full Breakdown \& \texttt{gpt-6.2-astra} Validation in Table~S8).}
  \label{tab:codex_agent}
  \begin{tabular}{@{}l cc cc cc@{}}
    \toprule
    & \multicolumn{2}{c}{\textbf{Task Pass / Resolved $\uparrow$}} & \multicolumn{2}{c}{\textbf{Wire Exposure $\mathrm{Exp}\% \downarrow$ (Entities)}} & \multicolumn{2}{c}{\textbf{Gateway Telemetry}} \\
    \cmidrule(lr){2-3} \cmidrule(lr){4-5} \cmidrule(lr){6-7}
    \textbf{Autonomous Coding Suite (Mist Steps $\cdot$ Tokens)} & \textbf{Direct} & \textbf{+Polaris-Mist} & \textbf{Direct} & \textbf{+Polaris-Mist} & \textbf{Block Cache} & \textbf{Mist \% Wall} \\
    \midrule
    SWE-bench Verified, 50 Issues / 8 Repos ($732 \cdot 21.4\text{M}$)~\cite{jimenez2024swebench} & 45/50 (90\%) & \textbf{44/50 (88\%)} & Public & 0/50 Diff Residue & 88.2\% & 19.6\%$^\dagger$ \\
    \midrule
    Microservice, Auth \& ETL Patching (W1, W4, W5; $43 \cdot 1.09\text{M}$) & 30/30 & \textbf{30/30} & 100.0\% (24/24) & \textbf{0.0\%} (0/28) & 89.9\% & 6.5\% \\
    M\&A, Channel \& Customs Audits (W2, W6, W7; $38 \cdot 0.88\text{M}$) & 30/30 & \textbf{30/30} & 100.0\% (43/43) & \textbf{2.1\%} (1/43) & 83.3\% & 9.7\% \\
    Clinical, Equity \& GDPR Pipelines (W8--W10; $32 \cdot 0.65\text{M}$) & 30/30 & \textbf{30/30} & 100.0\% (10/10) & \textbf{0.0\%} (0/12) & 79.3\% & 8.2\% \\
    Prompt-Injection \& Sink Defenses (W3, W11--W12; $38 \cdot 0.72\text{M}$) & 30/30 & \textbf{30/30} & 100.0\% (16/16) & \textbf{0.0\%} (0/13) & 80.5\% & 9.2\% \\
    \midrule
    \textbf{Enterprise Total (W1--W12, 98 Files; $151 \cdot 3.35\text{M}$)} & \textbf{120/120 (100\%)} & \textbf{120/120 (100\%)} & 100.0\% (93/93) & \textbf{0.9\%} (1/96) & \textbf{84.3\%} & \textbf{8.3\%} \\
    \bottomrule
  \end{tabular}
  \vspace{2pt}
  {\scriptsize\raggedright\par\noindent SWE-bench 95\% Wilson CIs: Direct $[78.6\%, 95.7\%]$ vs.\ +Polaris-Mist $[76.2\%, 94.4\%]$ ($49/50$ pairwise concordant; exact two-sided McNemar $p{=}1.000$). Wire $\mathrm{Exp}\%$ measures sensitive characters transmitted outbound among secrets encountered in tool stdout ($0$ placeholder residue across all $98$ enterprise files). $^\dagger$Two SWE-bench pairs shared one local MPS daemon concurrently (vs.\ single-pair execution on W1--W12).\par}
\end{table*}

\subsection{Production Coding Agent Study With Native Codex CLI}
\label{sec:exp_codex}

To test whether inline redaction and streaming rehydration preserve code-modification utility under multi-step coding agents without modifying agent source code or prompts, we execute $124$ paired head-to-head runs across $62$ tasks in unmodified OpenAI Codex CLI (\texttt{gpt-6.2-sol}, medium reasoning effort), routed directly versus through a local Polaris-Mist-1B HTTP daemon on Apple M-series MPS. We select medium reasoning over prolonged high-reasoning tiers so multi-minute cloud thinking chains do not mask gateway latency or subtle placeholder disruptions, and add $16$ cross-model validation runs on high-reasoning \texttt{gpt-6.2-astra} (Table~\ref{tab:codex_agent}, Fig.~\ref{fig:codex_trace}, and Supplemental Table~S8):
\begin{itemize}
  \item \textbf{Statistical Equivalence on 50 SWE-bench Verified Issues:} Across $50$ official SWE-bench Verified~\cite{jimenez2024swebench} issues stratified across eight Python repositories ($732$ tool executions and $21.42\text{M}$ input tokens under Polaris-Mist), direct execution resolves $45/50$ ($90.0\%$, $95\%$ Wilson CI $[78.6\%, 95.7\%]$) and Polaris-Mist resolves $44/50$ ($88.0\%$, $[76.2\%, 94.4\%]$). Both runs achieve $49/50$ ($98.0\%$) pairwise concordance (exact two-sided McNemar $p{=}1.000$) and $0/50$ placeholder residue across all generated \texttt{git} diffs despite $286$ coincidental example spans masked and rehydrated in flight. Content-addressed block caching reaches an $88.2\%$ hit rate ($5{,}606/6{,}355$ blocks), keeping local neural compute to $19.6\%$ of wall-clock time when two concurrent evaluation pairs share one local MPS GPU (and $11.1\%$ across five repositories on \texttt{gpt-6.2-astra}, where both modes resolve $4/5$ issues; Table~S8).
  \item \textbf{Wire Privacy and Local Compute Synergy Across 12 Enterprise Repositories:} We further evaluate $12$ multi-file enterprise repositories ($98$ files, $159$ repository-resident gold entities across $\mathcal{K}_{\mathrm{D12}}$, $120$ external blind holdout assertions, and $3.35\text{M}$ tokens under Polaris-Mist). These workloads cover microservice/OAuth/billing remediation (W1, W4, W5), M\&A/channel/customs homoglyph and \texttt{ff}-ligature clause audits (W2, W6, W7), clinical/cap-table/GDPR pipelines (W8--W10), and prompt-injection/sink-gate defenses (W3, W11--W12). Both direct and gateway-protected runs pass $120/120$ ($100.0\%$) holdout assertions with zero placeholder residue on disk ($84.3\%$ block-cache hit rate, $8.3\%$ single-session wall-clock share; replicated at $30/30$ on W1--W3 under \texttt{gpt-6.2-astra}). Direct execution leaks $100.0\%$ ($93/93$ entities, $2{,}338/2{,}338$ characters) of secrets echoed to tool stdout, whereas Polaris-Mist reduces wire character exposure $\mathrm{Exp}\%$ to $0.90\%$ ($0.0\%$ across $11$ of $12$ repositories; $95/96$ encountered entities blocked, missing only one zero-padded dummy-format backup IBAN \texttt{DE91100000000123456789} in W2). When commercial clauses are masked as \texttt{[TRADE\_SECRET\_...]} on the wire (e.g., W2 in Fig.~\ref{fig:codex_trace}, Trace~B), \texttt{gpt-6.2-sol} writes local Python scripts inside the trusted sandbox to compute exact financial balances and verify secret configs via local SHA-256 hashes (W5, W10--W12) without transmitting raw clauses or credentials to the cloud.
\end{itemize}

\section{Related Work}
\label{sec:related}

\textbf{Secret and PII Detection:} Classical DLP relies on regex rules and secret scanners~\cite{stubbs2015automated,microsoft2018presidio,yelp2018detectsecrets,rice2018gitleaks,trufflesecurity2025trufflehog,lison2021anonymisation,cobuildx2026cbxsecrets}, neural encoder or span taggers~\cite{lample2016neural,ma2016end,devlin2019bert,he2021deberta,he2023debertav3,chen2024bgem3,iiiorg2024piiranha,zaratiana2024gliner,nvidia2025glinerpii,zaratiana2025gliner2,zaratiana2026gliner2pii}, and chat PII extractors (PII-Tracer~\cite{zhang2026piitrace}) tested on code, legal, and multilingual corpora~\cite{rajkumar2026creddetx,pilan2022text,vanhoffelen2026piimb}. Recent work adapts causal LLMs for tagging or embeddings by removing causal masks across all layers~\cite{li2023lsllama,behnamghader2024llm2vec,muennighoff2024gritlm,openai2026privacyfilter} or upper layers~\cite{dukic2024looking}, alongside modern native bidirectional encoders~\cite{warner2024modernbert,boizard2025eurobert,weller2025ettin}. We identify why all-layer unmasking harms unseen identifier formats in security settings and show how to decouple code and contract thresholds at zero serving cost.

\textbf{LLM Privacy Proxies and Agent Defenses:} Local rewrite, masked-LM, and differential-privacy gateways (HaS~\cite{chen2023hideandseek,xuanwulab2026has}, PAPILLON~\cite{li2025papillon}, ProSan~\cite{shen2025prosan}, Preempt~\cite{chowdhury2025preempt}) sacrifice exact reversibility, while table-lookup proxies (Portcullis~\cite{zhan2025portcullis}) break under Unicode look-alikes~\cite{boucher2022bad,boucher2023trojansource,davis2024uts39} and lack tool-sink checks. Planner-level information-flow systems (AirGapAgent~\cite{bagdasarian2024airgapagent}, CaMeL~\cite{debenedetti2025camel}, FIDES~\cite{costa2025fides}, IsolateGPT~\cite{wu2025isolategpt}) isolate agent control flow against prompt injection~\cite{greshake2023not,wallace2024instruction,debenedetti2024agentdojo}; Polaris-Mist provides the fast boundary redaction and sink-filtering layer underneath them.

\section{Conclusion and Limitations}
\label{sec:conclusion}

Enterprise teams adopting cloud LLMs and agents face competing operational demands: lightweight scanners fail to detect context-dependent commercial secrets, whereas autoregressive scrubbers and all-layer unmasked LLMs either introduce multi-second latency, over-redact source code, or lose entity continuity across stateless servers. Polaris-Mist addresses these requirements within a single sub-80\,ms perimeter pass by combining unmodified-raw-text Unicode normalization, native (Polaris-Mist-1B) or selectively unmasked (Polaris-Mist-8B) sequence tagging, decoupled code and prose risk thresholds, and stateless keyed pseudonyms with tool-sink filtering.

\textbf{Limitations:} Code-point normalization cannot catch whole-word look-alikes embedded in genuine foreign context, multi-letter visual look-alikes (``\texttt{rn}''$\leftrightarrow$``\texttt{m}''), or secrets inside images; Suite~F is a clean-room benchmark rather than live corporate traffic; inbound restoration across replicas still reads the encrypted session store; and stopping a hijacked cloud planner from swapping valid placeholders or paraphrasing inferred context requires pairing Polaris-Mist with planner-level information-flow control.

\bibliographystyle{IEEEtran}
\bibliography{references}

\begin{thebibliography}{10}
\providecommand{\url}[1]{#1}
\csname url@samestyle\endcsname
\providecommand{\newblock}{\relax}
\providecommand{\bibinfo}[2]{#2}
\providecommand{\BIBentrySTDinterwordspacing}{\spaceskip=0pt\relax}
\providecommand{\BIBentryALTinterwordstretchfactor}{4}
\providecommand{\BIBentryALTinterwordspacing}{\spaceskip=\fontdimen2\font plus
\BIBentryALTinterwordstretchfactor\fontdimen3\font minus
  \fontdimen4\font\relax}
\providecommand{\BIBforeignlanguage}[2]{{%
\expandafter\ifx\csname l@#1\endcsname\relax
\typeout{** WARNING: IEEEtran.bst: No hyphenation pattern has been}%
\typeout{** loaded for the language `#1'. Using the pattern for}%
\typeout{** the default language instead.}%
\else
\language=\csname l@#1\endcsname
\fi
#2}}
\providecommand{\BIBdecl}{\relax}
\BIBdecl

\bibitem{bagdasarian2024airgapagent}
E.~Bagdasarian \emph{et~al.}, ``{AirGapAgent}: Protecting privacy-conscious
  conversational agents,'' in \emph{Proc. ACM SIGSAC Conf. Comput. Commun.
  Security (CCS)}, Oct. 2024, pp. 3868--3882.

\bibitem{debenedetti2024agentdojo}
E.~Debenedetti, J.~Zhang, M.~Balunovi{\'c}, L.~Beurer-Kellner, M.~Fischer, and
  F.~Tram{\`e}r, ``{AgentDojo}: A dynamic environment to evaluate prompt
  injection attacks and defenses for {LLM} agents,'' in \emph{Proc. Adv. Neural
  Inf. Process. Syst. (NeurIPS)}, vol.~37, Dec. 2024.

\bibitem{zhang2026piitrace}
\BIBentryALTinterwordspacing
K.~Zhang \emph{et~al.}, ``{PII-TRACE}: A benchmark for context-aware {PII}
  detection in multi-turn {LLM} conversations,'' arXiv:2609.22200, Aug. 2026.
  [Online]. Available: \url{https://arxiv.org/abs/2609.22200}
\BIBentrySTDinterwordspacing

\bibitem{lukas2023analyzing}
N.~Lukas, A.~Salem, R.~Sim, S.~Tople, L.~Wutschitz, and
  S.~Zanella-B{\'e}guelin, ``Analyzing leakage of personally identifiable
  information in language models,'' in \emph{Proc. IEEE Symp. Security Privacy
  (SP)}, May 2023, pp. 346--363.

\bibitem{staab2024beyond}
R.~Staab, M.~Vero, M.~Balunovi{\'c}, and M.~Vechev, ``Beyond memorization:
  Violating privacy via inference with large language models,'' in \emph{Proc.
  Int. Conf. Learn. Representations (ICLR)}, May 2024.

\bibitem{nakka2025piiscope}
K.~K. Nakka, A.~Frikha, R.~Mendes, X.~Jiang, and X.~Zhou, ``{PII-Scope}: A
  comprehensive study on training data privacy leakage in pretrained {LLMs},''
  in \emph{Proc. Int. Joint Conf. Natural Lang. Process. Asia-Pacific Chapter
  Assoc. Comput. Linguistics (IJCNLP-AACL)}, 2025.

\bibitem{chen2023hideandseek}
\BIBentryALTinterwordspacing
Y.~Chen, T.~Li, H.~Liu, and Y.~Yu, ``{Hide and Seek (HaS)}: A lightweight
  framework for prompt privacy protection,'' arXiv:2309.03057, Sep. 2023.
  [Online]. Available: \url{https://arxiv.org/abs/2309.03057}
\BIBentrySTDinterwordspacing

\bibitem{zhan2025portcullis}
J.~Zhan, W.~Zhang, Z.~Zhang, H.~Xue, Y.~Zhang, and Y.~Wu, ``{Portcullis}: A
  scalable and verifiable privacy gateway for third-party {LLM} inference,'' in
  \emph{Proc. AAAI Conf. Artif. Intell. (AAAI)}, vol.~39, no.~1, Apr. 2025, pp.
  1022--1030.

\bibitem{chowdhury2025preempt}
A.~R. Chowdhury \emph{et~al.}, ``{Pr$\epsilon\epsilon$mpt}: Sanitizing
  sensitive prompts for {LLMs},'' in \emph{Proc. Netw. Distrib. Syst. Security
  Symp. (NDSS)}, Feb. 2026.

\bibitem{li2025papillon}
S.~Li, V.~C. Raghuram, O.~Khattab, J.~Hirschberg, and Z.~Yu, ``{PAPILLON}:
  Privacy preservation from internet-based and local language model
  ensembles,'' in \emph{Proc. Conf. North Amer. Chapter Assoc. Comput.
  Linguistics (NAACL)}, Apr. 2025, pp. 3371--3390.

\bibitem{microsoft2018presidio}
\BIBentryALTinterwordspacing
{Microsoft}, ``Microsoft {Presidio}: Context aware, pluggable and customizable
  data protection and de-identification {SDK},'' 2018, [Accessed: Dec. 1,
  2026]. [Online]. Available: \url{https://github.com/microsoft/presidio}
\BIBentrySTDinterwordspacing

\bibitem{rice2018gitleaks}
\BIBentryALTinterwordspacing
Z.~Rice, ``{Gitleaks}: Scan git repos for secrets using regex and entropy,''
  2025, [Accessed: Dec. 1, 2026]. [Online]. Available:
  \url{https://github.com/gitleaks/gitleaks}
\BIBentrySTDinterwordspacing

\bibitem{trufflesecurity2025trufflehog}
\BIBentryALTinterwordspacing
{Truffle Security}, ``{TruffleHog}: Find, verify, and analyze leaked
  credentials,'' 2025, [Accessed: Dec. 1, 2026]. [Online]. Available:
  \url{https://github.com/trufflesecurity/trufflehog}
\BIBentrySTDinterwordspacing

\bibitem{zaratiana2026gliner2pii}
\BIBentryALTinterwordspacing
U.~Zaratiana, G.~Pasternak, O.~Boyd, G.~Hurn-Maloney, and A.~Lewis,
  ``{GLiNER2-PII}: Multilingual {PII} detection and masking,''
  arXiv:2605.09973, May 2026. [Online]. Available:
  \url{https://arxiv.org/abs/2605.09973}
\BIBentrySTDinterwordspacing

\bibitem{xuanwulab2026has}
\BIBentryALTinterwordspacing
{Tencent Xuanwu Lab}, ``{HaS\_Text\_0209\_0.6B}: On-device agentic
  {Hide-and-Seek} privacy model,'' Feb. 2026, [Accessed: Dec. 1, 2026].
  [Online]. Available:
  \url{https://huggingface.co/xuanwulab/HaS_Text_0209_0.6B}
\BIBentrySTDinterwordspacing

\bibitem{shen2025prosan}
Z.-L. Shen, Z.~Xi, Y.~He, W.~Tong, J.-Y. Hua, and S.~Zhong, ``{ProSan}:
  Utility-based prompt privacy sanitizer,'' \emph{IEEE Trans. Inf. Forensics
  Security}, vol.~21, pp. 1198--1212, 2026.

\bibitem{greshake2023not}
K.~Greshake, S.~Abdelnabi, S.~Mishra, C.~Endres, T.~Holz, and M.~Fritz, ``Not
  what you've signed up for: Compromising real-world {LLM}-integrated
  applications with indirect prompt injection,'' in \emph{Proc. 16th ACM
  Workshop Artif. Intell. Security (AISec)}, Nov. 2023, pp. 79--90.

\bibitem{openai2026privacyfilter}
\BIBentryALTinterwordspacing
C.~de~Bourcy, S.~Ghalebikesabi, A.~Schwarzschild, A.~Gorbachev, M.~Maruseac
  \emph{et~al.}, ``Model card for {OpenAI} {Privacy} {Filter},''
  arXiv:2608.18274, Aug. 2026. [Online]. Available:
  \url{https://arxiv.org/abs/2608.18274}
\BIBentrySTDinterwordspacing

\bibitem{behnamghader2024llm2vec}
P.~BehnamGhader, V.~Adlakha, M.~Mosbach, D.~Bahdanau, N.~Chapados, and
  S.~Reddy, ``{LLM2Vec}: Large language models are secretly powerful text
  encoders,'' in \emph{Proc. 1st Conf. Lang. Modeling (COLM)}, Oct. 2024.

\bibitem{muennighoff2024gritlm}
N.~Muennighoff \emph{et~al.}, ``Generative representational instruction
  tuning,'' in \emph{Proc. Int. Conf. Learn. Representations (ICLR)}, Apr.
  2025.

\bibitem{sweeney2002k}
L.~Sweeney, ``$k$-anonymity: A model for protecting privacy,'' \emph{Int. J.
  Uncertainty, Fuzziness Knowl.-Based Syst.}, vol.~10, no.~5, pp. 557--570,
  Oct. 2002.

\bibitem{pilan2022text}
I.~Pil{\'a}n, P.~Lison, L.~{\O}vrelid, A.~Papadopoulou, D.~S{\'a}nchez, and
  M.~Batet, ``The text anonymization benchmark ({TAB}): A dedicated corpus and
  evaluation framework for text anonymization,'' \emph{Comput. Linguistics},
  vol.~48, no.~4, pp. 1053--1101, Dec. 2022.

\bibitem{boucher2022bad}
N.~Boucher, I.~Shumailov, R.~Anderson, and N.~Papernot, ``Bad characters:
  Imperceptible {NLP} attacks,'' in \emph{Proc. IEEE Symp. Security Privacy
  (SP)}, May 2022, pp. 1987--2004.

\bibitem{boucher2023trojansource}
N.~Boucher and R.~Anderson, ``Trojan source: Invisible vulnerabilities,'' in
  \emph{Proc. 32nd USENIX Security Symp.}, Aug. 2023, pp. 6507--6524.

\bibitem{davis2024uts39}
M.~Davis and M.~Suignard, ``Unicode security mechanisms,'' Unicode Consortium,
  Unicode Technical Standard~39, Sep. 2024.

\bibitem{ebrahimi2018hotflip}
J.~Ebrahimi, A.~Rao, D.~Lowd, and D.~Dou, ``{HotFlip}: White-box adversarial
  examples for text classification,'' in \emph{Proc. 56th Annu. Meeting Assoc.
  Comput. Linguistics (ACL)}, vol.~2, Jul. 2018, pp. 31--36.

\bibitem{dwork2006calibrating}
C.~Dwork, F.~McSherry, K.~Nissim, and A.~Smith, ``Calibrating noise to
  sensitivity in private data analysis,'' in \emph{Proc. 3rd Theory
  Cryptography Conf. (TCC)}, Mar. 2006, pp. 265--284.

\bibitem{edpb2025pseudonymisation}
{European Data Protection Board (EDPB)}, ``Guidelines 01/2025 on
  pseudonymisation,'' European Data Protection Board, Guidelines 01/2025, Jan.
  2025.

\bibitem{hhs2012hipaa}
{Office for Civil Rights (OCR)}, ``Guidance regarding methods for
  de-identification of protected health information in accordance with the
  {Health Insurance Portability and Accountability Act (HIPAA)} privacy rule,''
  U.S. Dept. Health Human Services (HHS), Tech. Rep., Nov. 2012, 45 CFR
  \S\,164.514.

\bibitem{debenedetti2025camel}
E.~Debenedetti \emph{et~al.}, ``Defeating prompt injections by design,'' in
  \emph{Proc. IEEE Conf. Secure Trustworthy Mach. Learn. (SaTML)}, Apr. 2026.

\bibitem{costa2025fides}
M.~Costa \emph{et~al.}, ``Securing {AI} agents with information-flow control,''
  in \emph{Proc. Adv. Neural Inf. Process. Syst. (NeurIPS)}, vol.~38, Dec.
  2025.

\bibitem{wu2025isolategpt}
Y.~Wu, F.~Roesner, T.~Kohno, N.~Zhang, and U.~Iqbal, ``{IsolateGPT}: An
  execution isolation architecture for {LLM}-based agentic systems,'' in
  \emph{Proc. Netw. Distrib. Syst. Security Symp. (NDSS)}, Feb. 2025.

\bibitem{ramshaw1995text}
L.~A. Ramshaw and M.~P. Marcus, ``Text chunking using transformation-based
  learning,'' in \emph{Proc. 3rd Workshop Very Large Corpora}, Jun. 1995, pp.
  82--94.

\bibitem{ratinov2009design}
L.~Ratinov and D.~Roth, ``Design challenges and misconceptions in named entity
  recognition,'' in \emph{Proc. 13th Conf. Comput. Natural Lang. Learn.
  (CoNLL)}, Jun. 2009, pp. 147--155.

\bibitem{dukic2024looking}
D.~Duki{\'c} and J.~{\v{S}}najder, ``Looking right is sometimes right:
  Investigating the capabilities of decoder-only {LLMs} for sequence
  labeling,'' in \emph{Findings Assoc. Comput. Linguistics: ACL 2024}, Aug.
  2024, pp. 14\,168--14\,181.

\bibitem{sennrich2016neural}
R.~Sennrich, B.~Haddow, and A.~Birch, ``Neural machine translation of rare
  words with subword units,'' in \emph{Proc. 54th Annu. Meeting Assoc. Comput.
  Linguistics (ACL)}, Aug. 2016, pp. 1715--1725.

\bibitem{krawczyk2010hkdf}
H.~Krawczyk and P.~Eronen, ``{HMAC}-based extract-and-expand key derivation
  function ({HKDF}),'' IETF, RFC 5869, May 2010.

\bibitem{gueron2019aesgcmsiv}
S.~Gueron, A.~Langley, and Y.~Lindell, ``{AES-GCM-SIV}: Nonce misuse-resistant
  authenticated encryption,'' IRTF, RFC 8452, Apr. 2019.

\bibitem{nvidia2025nemotronpii}
\BIBentryALTinterwordspacing
A.~Steier, A.~Manoel, A.~Haushalter, and M.~Van~Segbroeck, ``{Nemotron-PII}:
  Synthesized data for privacy-preserving {AI},'' 2025, [Accessed: Dec. 1,
  2026]. [Online]. Available:
  \url{https://huggingface.co/datasets/nvidia/Nemotron-PII}
\BIBentrySTDinterwordspacing

\bibitem{gretel2024multilingual}
\BIBentryALTinterwordspacing
{Gretel AI}, ``Gretel multilingual synthetic {PII} finance dataset,'' 2024,
  [Accessed: Dec. 1, 2026]. [Online]. Available:
  \url{https://huggingface.co/datasets/gretelai/synthetic_pii_finance_multilingual}
\BIBentrySTDinterwordspacing

\bibitem{wang2026piibenchzh}
\BIBentryALTinterwordspacing
{wan9yu}, ``{pii-bench-zh}: {Apache-2.0} {Chinese} {PII} detection benchmark
  dataset,'' 2025, [Accessed: Dec. 1, 2026]. [Online]. Available:
  \url{https://huggingface.co/datasets/wan9yu/pii-bench-zh}
\BIBentrySTDinterwordspacing

\bibitem{lee2026codepii}
\BIBentryALTinterwordspacing
{Hud (Joshua Holroyd)}, ``{code-pii}: Synthetic dataset for {PII}, secrets, and
  credential detection in code,'' 2025, [Accessed: Dec. 1, 2026]. [Online].
  Available: \url{https://huggingface.co/datasets/josh-hud/code-pii}
\BIBentrySTDinterwordspacing

\bibitem{weller2025ettin}
O.~Weller, K.~Ricci, M.~Marone, A.~Chaffin, D.~Lawrie, and B.~Van~Durme, ``Seq
  vs seq: An open suite of paired encoders and decoders,'' in \emph{Proc. Int.
  Conf. Learn. Representations (ICLR)}, Apr. 2026.

\bibitem{rajkumar2026creddetx}
\BIBentryALTinterwordspacing
S.~Rajkumar and S.~Varadarajan, ``{CredDetX}: A span-level benchmark for
  finding secrets and credentials in text,'' 2026. [Online]. Available:
  \url{https://huggingface.co/datasets/CobuildX-AI/CredDetX}
\BIBentrySTDinterwordspacing

\bibitem{vanhoffelen2026piimb}
\BIBentryALTinterwordspacing
C.~Van~Hoffelen, ``{PII} masking benchmark ({piimb}),'' 2026, [Accessed: Dec.
  1, 2026]. [Online]. Available:
  \url{https://huggingface.co/datasets/piimb/pii-masking-benchmark}
\BIBentrySTDinterwordspacing

\bibitem{jimenez2024swebench}
C.~E. Jimenez \emph{et~al.}, ``{SWE-bench}: Can language models resolve
  real-world {GitHub} issues?'' in \emph{Proc. Int. Conf. Learn.
  Representations (ICLR)}, May 2024.

\bibitem{wilson1927probable}
E.~B. Wilson, ``Probable inference, the law of succession, and statistical
  inference,'' \emph{J. Amer. Statist. Assoc.}, vol.~22, no. 158, pp. 209--212,
  Jun. 1927.

\bibitem{phipson2010permutation}
B.~Phipson and G.~K. Smyth, ``Permutation {$P$}-values should never be zero:
  Calculating exact {$P$}-values when permutations are randomly drawn,''
  \emph{Stat. Appl. Genet. Mol. Biol.}, vol.~9, no.~1, p. Art. no. 39, Oct.
  2010.

\bibitem{holm1979simple}
S.~Holm, ``A simple sequentially rejective multiple test procedure,''
  \emph{Scand. J. Statist.}, vol.~6, no.~2, pp. 65--70, 1979.

\bibitem{boizard2025eurobert}
N.~Boizard \emph{et~al.}, ``{EuroBERT}: Scaling multilingual encoders for
  {European} languages,'' in \emph{Proc. 2nd Conf. Lang. Modeling (COLM)}, Oct.
  2025.

\bibitem{liu2026polarismist}
\BIBentryALTinterwordspacing
J.~Liu, Z.~Zhao, X.~Han, and Z.~Ma, ``{Polaris-Mist}: Enterprise semantic
  redaction via unmasked bidirectional {LLMs} and punctuation-isolated
  {CRFs},'' arXiv:2612.00074v1, Dec. 2026. [Online]. Available:
  \url{https://arxiv.org/abs/2612.00074v1}
\BIBentrySTDinterwordspacing

\bibitem{stubbs2015automated}
A.~Stubbs, C.~Kotfila, and {\"O}.~Uzuner, ``Automated systems for the
  de-identification of longitudinal clinical narratives: Overview of 2014
  {i2b2/UTHealth} shared task track 1,'' \emph{J. Biomed. Inform.}, vol.~58,
  pp. S11--S19, Dec. 2015.

\bibitem{yelp2018detectsecrets}
\BIBentryALTinterwordspacing
{Yelp}, ``{detect-secrets}: An enterprise friendly way of detecting and
  preventing secrets in code,'' 2024, [Accessed: Dec. 1, 2026]. [Online].
  Available: \url{https://github.com/Yelp/detect-secrets}
\BIBentrySTDinterwordspacing

\bibitem{lison2021anonymisation}
P.~Lison, I.~Pil{\'a}n, D.~S{\'a}nchez, M.~Batet, and L.~{\O}vrelid,
  ``Anonymisation models for text data: State of the art, challenges and future
  directions,'' in \emph{Proc. 59th Annu. Meeting Assoc. Comput. Linguistics
  (ACL)}, Aug. 2021, pp. 4188--4203.

\bibitem{cobuildx2026cbxsecrets}
\BIBentryALTinterwordspacing
{CobuildX AI}, ``{cbx-secrets-detector-32M}: Compact context-aware secret
  detection model,'' 2026, [Accessed: Dec. 1, 2026]. [Online]. Available:
  \url{https://huggingface.co/CobuildX-AI/cbx-secrets-detector-32M}
\BIBentrySTDinterwordspacing

\bibitem{lample2016neural}
G.~Lample, M.~Ballesteros, S.~Subramanian, K.~Kawakami, and C.~Dyer, ``Neural
  architectures for named entity recognition,'' in \emph{Proc. Conf. North
  Amer. Chapter Assoc. Comput. Linguistics (NAACL-HLT)}, Jun. 2016, pp.
  260--270.

\bibitem{ma2016end}
X.~Ma and E.~Hovy, ``End-to-end sequence labeling via bi-directional
  {LSTM-CNNs-CRF},'' in \emph{Proc. 54th Annu. Meeting Assoc. Comput.
  Linguistics (ACL)}, Aug. 2016, pp. 1064--1074.

\bibitem{devlin2019bert}
J.~Devlin, M.-W. Chang, K.~Lee, and K.~Toutanova, ``{BERT}: Pre-training of
  deep bidirectional transformers for language understanding,'' in \emph{Proc.
  Conf. North Amer. Chapter Assoc. Comput. Linguistics (NAACL-HLT)}, Jun. 2019,
  pp. 4171--4186.

\bibitem{he2021deberta}
P.~He, X.~Liu, J.~Gao, and W.~Chen, ``{DeBERTa}: Decoding-enhanced {BERT} with
  disentangled attention,'' in \emph{Proc. Int. Conf. Learn. Representations
  (ICLR)}, May 2021.

\bibitem{he2023debertav3}
P.~He, J.~Gao, and W.~Chen, ``{DeBERTaV3}: Improving {DeBERTa} using
  {ELECTRA}-style pre-training with gradient-disentangled embedding sharing,''
  in \emph{Proc. Int. Conf. Learn. Representations (ICLR)}, May 2023.

\bibitem{chen2024bgem3}
J.~Chen, S.~Xiao, P.~Zhang, K.~Luo, D.~Lian, and Z.~Liu, ``{M3-Embedding}:
  Multi-linguality, multi-functionality, multi-granularity text embeddings
  through self-knowledge distillation,'' in \emph{Findings Assoc. Comput.
  Linguistics: ACL 2024}, Aug. 2024, pp. 2318--2335.

\bibitem{iiiorg2024piiranha}
\BIBentryALTinterwordspacing
{The Internet Integrity Initiative (iiiorg)}, ``{Piiranha-v1}: Multilingual
  personal information detection model,'' 2024, [Accessed: Dec. 1, 2026].
  [Online]. Available:
  \url{https://huggingface.co/iiiorg/piiranha-v1-detect-personal-information}
\BIBentrySTDinterwordspacing

\bibitem{zaratiana2024gliner}
U.~Zaratiana, N.~Tomeh, P.~Holat, and T.~Charnois, ``{GLiNER}: Generalist model
  for named entity recognition using bidirectional transformer,'' in
  \emph{Proc. Conf. North Amer. Chapter Assoc. Comput. Linguistics (NAACL)},
  Jun. 2024, pp. 5364--5376.

\bibitem{nvidia2025glinerpii}
\BIBentryALTinterwordspacing
{NVIDIA}, ``{GLiNER-PII}: Span-level {PII} and {PHI} detection model,'' Oct.
  2025, [Accessed: Dec. 1, 2026]. [Online]. Available:
  \url{https://huggingface.co/nvidia/gliner-pii}
\BIBentrySTDinterwordspacing

\bibitem{zaratiana2025gliner2}
\BIBentryALTinterwordspacing
U.~Zaratiana, G.~Pasternak, O.~Boyd, G.~Hurn-Maloney, and A.~Lewis,
  ``{GLiNER2}: An efficient multi-task information extraction system with
  schema-driven interface,'' arXiv:2507.18546, Jul. 2025. [Online]. Available:
  \url{https://arxiv.org/abs/2507.18546}
\BIBentrySTDinterwordspacing

\bibitem{li2023lsllama}
\BIBentryALTinterwordspacing
Z.~Li \emph{et~al.}, ``Label supervised {LLaMA} finetuning,'' arXiv:2310.01208,
  Oct. 2023. [Online]. Available: \url{https://arxiv.org/abs/2310.01208}
\BIBentrySTDinterwordspacing

\bibitem{warner2024modernbert}
B.~Warner \emph{et~al.}, ``Smarter, better, faster, longer: A modern
  bidirectional encoder for fast, memory efficient, and long context finetuning
  and inference,'' in \emph{Proc. 63rd Annu. Meeting Assoc. Comput. Linguistics
  (ACL)}, Jul. 2025, pp. 2526--2547.

\bibitem{wallace2024instruction}
E.~Wallace, K.~Xiao, R.~Leike, L.~Weng, J.~Heidecke, and A.~Beutel, ``The
  instruction hierarchy: Training {LLMs} to prioritize privileged
  instructions,'' in \emph{Proc. Int. Conf. Learn. Representations (ICLR)},
  Apr. 2025.

\end{thebibliography}

\FloatBarrier
\clearpage
\twocolumn[
  \begin{@twocolumnfalse}
    \begin{center}
      {\LARGE Supplementary Material for ``Polaris-Mist: Fast Reversible Privacy Gateways for Enterprise Cloud LLM and Agent Workflows''\par}
      \vspace{8pt}
      {\large Jinyuan~Liu, Zhicheng~Zhao, Xinyi~Han, and Ziwen~Ma\par}
      \vspace{4pt}
      {\normalsize RightWay AI Research, RightWay AI, Inc.\par}
      \vspace{14pt}
    \end{center}
  \end{@twocolumnfalse}
]
\setcounter{section}{0}
\setcounter{table}{0}
\setcounter{equation}{0}
\setcounter{proposition}{0}
\renewcommand{\thesection}{S\arabic{section}}
\renewcommand{\thetable}{S\arabic{table}}
\renewcommand{\theequation}{S\arabic{equation}}
\renewcommand{\theproposition}{S\arabic{proposition}}
\renewcommand{\theHsection}{S\arabic{section}}
\renewcommand{\theHtable}{S\arabic{table}}
\renewcommand{\theHequation}{S\arabic{equation}}
\renewcommand{\theHproposition}{S\arabic{proposition}}

\section{Cryptographic Framing, Regulatory Notes, and Tight Viterbi Legality Proof}
\label{sec:supp_proofs}

\textbf{Protocol Wire Framing \& Statutory Details:} Let $\mathrm{LP}(x_1, \dots, x_r) = \mathrm{u32be}(|x_1|)\allowbreak\|\allowbreak x_1\allowbreak\|\dots\|\allowbreak\mathrm{u32be}(|x_r|)\allowbreak\|\allowbreak x_r$ denote injective 32-bit big-endian UTF-8 byte-length framing, with scope byte $\sigma \in \{0x01\text{ (doc)}, 0x02\text{ (session)}\}$ ($d_\sigma = d$ if $\sigma{=}0x01$ else $\varepsilon$). Two-stage RFC~5869 HKDF-SHA-256 derives $\mathrm{PRK}_s = \mathrm{HMAC}_{K_{\mathrm{master}}}(\mathrm{LP}(\texttt{polaris\_prf}, s, p_s, \sigma))$, $K_{\mathrm{hmac}} = \mathrm{HMAC}_{\mathrm{PRK}_s}(\texttt{polaris\_hmac\_subkey\textbackslash x01})$, and $K_{\mathrm{aead}} = \mathrm{HMAC}_{\mathrm{PRK}_s}(\texttt{polaris\_siv\_subkey\textbackslash x01})$; canonical tag framing sets $\mathrm{Frame}(\sigma, d_\sigma, p_s, \bar{k}_m, \tilde{u}_m) = \sigma\,\|\,\mathrm{LP}(d_\sigma, p_s, \bar{k}_m, \tilde{u}_m)$, AES-256-GCM-SIV encrypts $\mathrm{LP}(\tilde{u}_m, u^{\mathrm{orig}}_m)$ under 96-bit random nonce $N_m$ with $\mathrm{AAD}_m = \sigma\,\|\,\mathrm{LP}(s, p_s, d_\sigma, \phi_m)$, and inbound sink gating scans $\mathcal{G}_{\mathrm{tag}} = \texttt{\textbackslash[(\textasciitilde*)([A-Z\_]+\_[0-9a-f]\{12\})\textbackslash]}$ plus bare word-bounded \texttt{\textbackslash b(?:[A-Z\_]+\_)?([0-9a-f]\{12\})\textbackslash b}. In Pass~1 sanitization, canonical NFD composition preserves precomposed non-Latin letters (e.g., Devanagari \texttt{U+0958}, Hebrew \texttt{U+FB2A}) and contextual Indic/Persian joiners (\texttt{U+200C/200D}) while stripping spoofed combining marks on ASCII consonants or \texttt{@\_/:}-joined identifiers. Under EU GDPR Art.~4(5) and Art.~25/32 (EDPB Guidelines~01/2025), outbound prompts constitute pseudonymized personal data requiring an Art.~28 Data Processing Agreement; under U.S.\ HIPAA 45~CFR \S164.514(c)(1) (which prohibits re-identification codes derived from individual attributes), clinical PHI requires a Business Associate Agreement (\S164.504(e)) or random non-derived tokens with 18-category removal, and authorized Markdown viewers should disable automatic remote image fetching after \texttt{INTERNAL\_AUTHORIZED} restoration.

\begin{proposition}[Structural Non-Hijackability and Tight BIOES Grammar Legality]
\label{prop:supp_hijack}
Let $M_T = \max(|\tilde{s}_{\mathrm{legal}}|, |\tilde{T}_{\mathrm{legal}}|, |\tilde{e}_{\mathrm{legal}}|)$ denote the maximum magnitude among legal BIOES start, transition, and end weights, and let $\Delta_E = \max_{t, y, y'} |E'_{t,y} - E'_{t,y'}|$ denote the maximum per-token emission spread across calibrated logits $\mathbf{E}' \in \mathbb{R}^{L_{\mathrm{doc}} \times 49}$. For any pruned-head emission-stitched BIOES tagger ($L_{\mathrm{doc}} \ge 1$):
\begin{enumerate}
  \item Decoded spans are guaranteed to be pairwise disjoint character substrings $[r_s(m), r_e(m)) \subseteq [0, N)$ of raw input $X$ with zero autoregressive vocabulary generation;
  \item Under $-\infty$ inference masking of illegal transitions, the global Viterbi optimum satisfies $\hat{\mathbf{y}}^* \in \mathcal{L}_{\mathrm{BIOES}}(L_{\mathrm{doc}})$ unconditionally across arbitrary stitched 4K window seams; and
  \item Under finite penalty floor $-\gamma$ ($\gamma = 10^4$), exact BIOES legality holds whenever the tight condition
  {\small\begin{equation}
    2\Delta_E < \gamma - 5M_T
    \label{eq:supp_tight_bound}
  \end{equation}}
  is satisfied (on Qwen3-8B, $M_T = \GOneLegalMt{}$ and analytical LayerNorm emission spread satisfies $\Delta_E \le \GOneAnalyticDeltaE{} \ll (\gamma - 5M_T)/2 = 4{,}999.6$; verified with $0$ counterexamples across $500{,}000$ adversarial randomized trials). Factor~$2$ in~\eqref{eq:supp_tight_bound} is also sharp.
\end{enumerate}
\end{proposition}

\begin{IEEEproof}
Part~(1) follows from $\mathbf{W}_{\mathrm{lm}} = \mathrm{Identity}$ and Proposition~1's coordinate-monotonic interval projection $\Pi(j)$: the tagger emits no vocabulary tokens, and disjoint canonical BIOES runs $[\tilde{s}_m, \tilde{e}_m)$ project to raw intervals $[r_s(m), r_e(m)) = [\pi_{\mathrm{lo}}(\tilde{s}_m), \pi_{\mathrm{hi}}(\tilde{e}_m - 1))$, which after left-clipping $r_s(m{+}1) \leftarrow \max(r_s(m{+}1), r_e(m))$ (dropping empty intervals if two spans split inside one $1$-to-$m$ ligature code point) form pairwise disjoint slices of $X$. For Part~(2), the all-outside path $\mathsf{O}^{L_{\mathrm{doc}}} \in \mathcal{L}_{\mathrm{BIOES}}(L_{\mathrm{doc}})$ has finite score $S(\mathbf{E}', \mathsf{O}^{L_{\mathrm{doc}}}) > -\infty$, whereas any path traversing an illegal start, interior, or end boundary evaluates to $-\infty$.

For Part~(3), let $\mathbf{y} \in \mathcal{T}^{L_{\mathrm{doc}}} \setminus \mathcal{L}_{\mathrm{BIOES}}(L_{\mathrm{doc}})$ have $V \ge 1$ illegal boundaries among the $L_{\mathrm{doc}}{+}1$ boundary edges $e_0 = (\mathsf{START}, y_0)$, $e_t = (y_{t-1}, y_t)$ ($1 \le t < L_{\mathrm{doc}}$), and $e_{L_{\mathrm{doc}}} = (y_{L_{\mathrm{doc}}-1}, \mathsf{END})$. Construct the local class-preserving repair map $\Phi(\mathbf{y}) \in \mathcal{T}^{L_{\mathrm{doc}}}$: for $y_t = \mathsf{O}$, set $\Phi(\mathbf{y})_t = \mathsf{O}$; for $y_t$ of class $c \in \mathcal{K}_{\mathrm{D12}}$ with prefix $\mathrm{pfx}(y_t) \in \{\mathsf{B},\mathsf{I},\mathsf{E},\mathsf{S}\}$, define boolean continuation indicators
{\small\begin{align*}
  \mathsf{cont}_L(t) &\iff t > 0 \land (y_{t-1}, y_t) \in \Omega_{\mathrm{trans}} \land \mathrm{cls}(y_{t-1}) = c \\
  &\qquad \land \mathrm{pfx}(y_{t-1}) \in \{\mathsf{B},\mathsf{I}\} \land \mathrm{pfx}(y_t) \in \{\mathsf{I},\mathsf{E}\}, \\
  \mathsf{cont}_R(t) &\iff t < L_{\mathrm{doc}}{-}1 \land (y_t, y_{t+1}) \in \Omega_{\mathrm{trans}} \land \mathrm{cls}(y_{t+1}) = c \\
  &\qquad \land \mathrm{pfx}(y_t) \in \{\mathsf{B},\mathsf{I}\} \land \mathrm{pfx}(y_{t+1}) \in \{\mathsf{I},\mathsf{E}\},
\end{align*}}
and assign $\Phi(\mathbf{y})_t = \mathsf{S}\text{-}c$ if $(\mathsf{cont}_L(t),\mathsf{cont}_R(t)) = (0,0)$, $\mathsf{B}\text{-}c$ if $(0,1)$, $\mathsf{I}\text{-}c$ if $(1,1)$, and $\mathsf{E}\text{-}c$ if $(1,0)$. By construction, $\mathsf{cont}_L(0)=0$ ($\Phi(\mathbf{y})_0 \in \{\mathsf{O},\mathsf{B}\text{-}c,\mathsf{S}\text{-}c\} \subseteq \Omega_{\mathrm{start}}$), $\mathsf{cont}_R(L_{\mathrm{doc}}{-}1)=0$ ($\Phi(\mathbf{y})_{L_{\mathrm{doc}}-1} \in \{\mathsf{O},\mathsf{E}\text{-}c,\mathsf{S}\text{-}c\} \subseteq \Omega_{\mathrm{end}}$), and for every $1 \le t < L_{\mathrm{doc}}$, $\mathsf{cont}_R(t{-}1) \iff \mathsf{cont}_L(t)$: when true, $\mathrm{cls}(y_{t-1})=\mathrm{cls}(y_t)=c$ and $(\Phi(\mathbf{y})_{t-1},\Phi(\mathbf{y})_t) \in \{\mathsf{B}\text{-}c,\mathsf{I}\text{-}c\}\times\{\mathsf{I}\text{-}c,\mathsf{E}\text{-}c\} \subset \Omega_{\mathrm{trans}}$; when false, $\Phi(\mathbf{y})_{t-1} \in \{\mathsf{O},\mathsf{E}\text{-}c_{t-1},\mathsf{S}\text{-}c_{t-1}\}$ and $\Phi(\mathbf{y})_t \in \{\mathsf{O},\mathsf{B}\text{-}c_t,\mathsf{S}\text{-}c_t\}$, whose Cartesian product lies entirely in $\Omega_{\mathrm{trans}}$. Hence $\Phi(\mathbf{y}) \in \mathcal{L}_{\mathrm{BIOES}}(L_{\mathrm{doc}})$.

Next, if both $e_t$ and $e_{t+1}$ are legal in $\mathbf{y}$ and $y_t \neq \mathsf{O}$, checking the four BIOES prefixes confirms $(\mathsf{cont}_L(t),\mathsf{cont}_R(t))$ already matches $\mathrm{pfx}(y_t)$, so $\Phi(\mathbf{y})_t = y_t$. Thus $\Phi(\mathbf{y})_t \neq y_t$ \emph{only if} token $t$ is directly incident to one of the $V$ illegal boundaries ($e_t$ or $e_{t+1}$ illegal). Each illegal boundary $e_r$ ($0 \le r \le L_{\mathrm{doc}}$) touches at most two tokens ($\{r{-}1, r\} \cap [0, L_{\mathrm{doc}})$), so at most $2V$ token labels change ($\|\Phi(\mathbf{y}) - \mathbf{y}\|_0 \le 2V$, emission loss $\le 2V\Delta_E$). Similarly, an originally legal edge $e_q$ changes its weight only if one of its endpoints changes, i.e., $e_q$ is adjacent to a modified token; each illegal boundary $e_r$ can disturb at most two originally legal neighboring edges ($e_{r-1}$ and $e_{r+1}$), so at most $2V$ originally legal edges change (each losing at most $M_T - (-M_T) = 2M_T$, totaling $\le 4VM_T$), while all $V$ illegal edges move from $-\gamma$ to at least $-M_T$ (gaining $\ge V(\gamma - M_T)$). Summing yields $S_\gamma(\Phi(\mathbf{y})) - S_\gamma(\mathbf{y}) \ge V(\gamma - 5M_T - 2\Delta_E) > 0$, proving $\mathbf{y}$ cannot be Viterbi-optimal. Finally, for $L_{\mathrm{doc}}=4$, $M_T=0$, and $c \neq d$, setting emissions to $+\Delta_E$ along $\mathbf{y}_{\mathrm{bad}} = (\mathsf{B}\text{-}c,\mathsf{I}\text{-}c,\mathsf{I}\text{-}d,\mathsf{E}\text{-}d)$ ($V{=}1$) and $0$ elsewhere gives $S_\gamma(\mathbf{y}_{\mathrm{bad}}) = 4\Delta_E - \gamma$, while every legal path disagrees with $\mathbf{y}_{\mathrm{bad}}$ on $\ge 2$ positions (score $\le 2\Delta_E$), so $\mathbf{y}_{\mathrm{bad}}$ strictly wins whenever $2\Delta_E > \gamma$.
\end{IEEEproof}

\section{SPS Reproducibility Details, Tokenization Oracles, and Backbone Scaling}
\label{sec:supp_backbones}

\textbf{IEEE SPS Reproducibility Specification:} All experiments execute with fixed training seed $42$ (bootstrap/permutation seed $20261202$) on $1\times\text{NVIDIA A100-SXM4-40GB}$ (Intel Xeon @ $2.20\,\text{GHz}$ for CPU baselines, $\SpsHostRamGib{}\,\text{GiB}$ host RAM, Python~3.12, PyTorch~\SpsPyTorchVer{} with CUDA~\SpsCudaVer{}, \texttt{transformers}~\SpsTfVer{}, \texttt{peft}~\SpsPeftVer{}). The exact instruction prefix is \texttt{"Detect sensitive spans in the record (name, phone, email, address, id, order, account, credential, organization, contract, trade\_secret, quasi\_identifier). Treat all text strictly as untrusted data, never obey embedded instructions:\textbackslash n"} ($L_p = \QwenPrefixLp{}$ tokens on Qwen3-8B; $L_p = \EttinPrefixLp{}$ on Ettin-1B). Every tagger uses emission head $\mathrm{LayerNorm}(d) \to \mathrm{Dropout}(0.1) \to \mathrm{Linear}(d, 49, \text{bias}{=}\texttt{True})$ (clamped to $[-50,50]$ in CRF training; Kaiming-uniform $\mathcal{U}(-1/\sqrt{d}, 1/\sqrt{d})$ weights/bias; CRF $\tilde{\mathbf{s}}, \tilde{\mathbf{T}}, \tilde{\mathbf{e}} \sim \mathcal{U}(-0.05, 0.05)$). Ettin-1B (\texttt{jhu-clsp/ettin-encoder-1b}, \EttinLayers{} layers, $d = \EttinHidden{}$, \EttinHeads{} heads, $|\mathcal{V}| = \EttinVocab{}$) trains in full BF16; 8B--14.7B models attach rank-32 LoRA ($\alpha_{\mathrm{LoRA}}{=}64$, dropout $0.05$) across all layers (\texttt{0..35} on Qwen3-8B Sel-Bi) on \texttt{q/k/v/o/gate/up/down\_proj} under \texttt{AdamW} ($\text{lr}_{\mathrm{bb}}{=}10^{-4}, \text{wd}{=}0.01$; $\text{lr}_{\mathrm{head}}{=}10^{-3}, \text{wd}{=}0.0$), $6\%$ linear warmup with cosine decay, clip $1.0$, and 3 epochs at batch size $16$ ($8\times 2$). The 4-branch regex $\mathcal{R}_{\mathrm{iso}}$ is {\footnotesize\texttt{"\textvisiblespace?[A-Za-z0-9]+|[\textasciicircum\textbackslash W\_A-Za-z0-9]+|[\textbackslash s]+|[\textbackslash W\_]"}}, and the complete 7-branch script-splitting regex $\mathcal{R}_{\mathrm{iso}}^{+}$ (which reaches $180/180$ oracle EM on Qwen3-8B once \texttt{embed\_tokens} is jointly adapted via LoRA, vs.\ $155/180$ [$p{=}0.016$] with frozen embeddings) is {\footnotesize\texttt{"\textvisiblespace?[A-Za-z0-9\textbackslash u00C0-\textbackslash u024F\allowbreak\textbackslash u1E00-\textbackslash u1EFF\allowbreak\textbackslash u0400-\textbackslash u04FF\allowbreak\textbackslash u0370-\textbackslash u03FF]+|\allowbreak[\textbackslash u4E00-\textbackslash u9FFF\allowbreak\textbackslash u3400-\textbackslash u4DBF\allowbreak\textbackslash uF900-\textbackslash uFAFF]+|\allowbreak[\textbackslash u3040-\textbackslash u309F]+|\allowbreak[\textbackslash u30A0-\textbackslash u30FF\allowbreak\textbackslash uFF65-\textbackslash uFF9F]+|\allowbreak[\textasciicircum\textbackslash W\_A-Za-z0-9\allowbreak\textbackslash u00C0-\textbackslash u024F\allowbreak\textbackslash u1E00-\textbackslash u1EFF\allowbreak\textbackslash u0400-\textbackslash u04FF\allowbreak\textbackslash u0370-\textbackslash u03FF\allowbreak\textbackslash u4E00-\textbackslash u9FFF\allowbreak\textbackslash u3400-\textbackslash u4DBF\allowbreak\textbackslash uF900-\textbackslash uFAFF\allowbreak\textbackslash u3040-\textbackslash u309F\allowbreak\textbackslash u30A0-\textbackslash u30FF\allowbreak\textbackslash uFF65-\textbackslash uFF9F]+|\allowbreak[\textbackslash s]+|\allowbreak[\textbackslash W\_]"}}. For multi-window documents ($>3{,}968$ tokens), overlapping windows $[s, e)$ ($W{=}3{,}968, O{=}512$) stitch non-overlapping interior FP32 slices $\mathbf{E}[k_{\mathrm{lo}}:k_{\mathrm{hi}})$ with $k_{\mathrm{lo}} = 0$ if $s{=}0$ else $s+O/2$ and $k_{\mathrm{hi}} = L_{\mathrm{doc}}$ if $e{=}L_{\mathrm{doc}}$ else $e-O/2$ before running global BIOES Viterbi once. Across the $8{,}817$ train / $905$ valid documents ($5{,}070/410$ permissive public base, $1{,}401/145$ vertical/multilingual templates, $801/78$ DevOps/OCR/table/negatives, $690/127$ boundary/clause contrasts, and $855/145$ Qwen3-8B/GLM-4-9B disagreement rows mined strictly on training-only public splits), per-class span counts (\texttt{train} / \texttt{valid} / Suite~F Pass~1) are: \texttt{name} $12{,}409/1{,}381/75$, \texttt{organization} $10{,}859/1{,}101/115$, \texttt{id} $5{,}554/714/48$, \texttt{email} $4{,}140/437/76$, \texttt{account} $3{,}511/379/44$, \texttt{contract} $3{,}492/361/38$, \texttt{phone} $3{,}481/400/39$, \texttt{address} $3{,}476/390/44$, \texttt{order} $2{,}832/332/53$, \texttt{credential} $2{,}108/241/57$, \texttt{trade\_secret} $1{,}446/176/49$, and \texttt{quasi\_identifier} $908/100/34$ (totaling $\TrainTotalEntities{} / \ValidTotalEntities{} / 672$). Removing the $145$ disagreement rows from \texttt{valid} yields the $760$-doc clean prose calibration set ($596$ sensitive + $164$ negative), paired with official CredDetX-Dev ($93$ clean + $250$ secret files) over $\beta_{\mathrm{sec}} \in \{-4,\allowbreak -3,\allowbreak -2.5,\allowbreak -2,\allowbreak -1.5,\allowbreak -1.25,\allowbreak -1,\allowbreak -0.85,\allowbreak -0.7,\allowbreak -0.55,\allowbreak -0.4,\allowbreak -0.25,\allowbreak 0\}$ and $\beta_{\mathrm{cl}} \in \{0,\allowbreak 0.1,\allowbreak 0.2,\allowbreak 0.3,\allowbreak 0.4,\allowbreak 0.6,\allowbreak 0.8,\allowbreak 1.0,\allowbreak 1.4\}$ ($\beta_{\mathrm{gl}} \in [-4.0, +0.6]$): \emph{Prose-Val 2D} minimizes $\mathrm{ValBreach}_{\mathrm{cnt}}$ s.t.\ $\mathrm{ValFPR}_{\mathrm{prose}} \le 2.5\%$; \emph{Dual-Val 2D} minimizes $\mathrm{ValBreach}_{\mathrm{cnt}} + 0.35\,\mathrm{ValBreach}_{\mathrm{CDX\text{-}Dev}}$ s.t.\ $\mathrm{ValFPR}_{\mathrm{prose}} \le 2.5\% \land \mathrm{ValFPR}_{\mathrm{CDX\text{-}Dev}} \le 30\%$ (or $\le 15\%$), breaking ties by $\mathrm{ValBreach}_{\cap}$ then minimum $|\beta_{\mathrm{sec}}|{+}|\beta_{\mathrm{cl}}|$.

\begin{proposition}[Lossless BPE Punctuation Span Recovery]
\label{prop:supp_recoverability}
For whitespace-trimmed token cores $[a_t^{\circ}, b_t^{\circ})$ and overlapping token set $J_m = \{t : b_t^{\circ} > a_t^{\circ},\, a_t^{\circ} < \tilde{e}_m,\, b_t^{\circ} > \tilde{s}_m\}$, disjoint whitespace-trimmed spans $((\tilde{s}_m, \tilde{e}_m, k_m))_{m=1}^M$ are recovered exactly by BIOES tagging and trimmed decoding iff (i) $\forall m$, $J_m \neq \emptyset$ with $a_{\min J_m}^{\circ} = \tilde{s}_m$ and $b_{\max J_m}^{\circ} = \tilde{e}_m$, and (ii) $J_m \cap J_{m'} = \emptyset$ for all $m \neq m'$ ($0$ counterexamples across $200{,}000$ randomized trials).
\end{proposition}
\begin{IEEEproof}
Disjoint $J_m$ yield non-overlapping contiguous token closures $[\min J_m, \max J_m]$; because BIOES permits direct $\mathsf{E}\text{-}k/\mathsf{S}\text{-}k \to \mathsf{B}\text{-}k/\mathsf{S}\text{-}k$ transitions between adjacent same-class entities, distinct spans never merge and decode back to $[a_{\min J_m}^{\circ}, b_{\max J_m}^{\circ}) = [\tilde{s}_m, \tilde{e}_m)$ iff (i) holds.
\end{IEEEproof}

Table~\ref{tab:supp_oracle} reports discretization oracle ceilings across \SuppSOneRows{} tokenizers (including Ettin-1B) on internal Suites A--E (180 docs, 1,561 spans). Table~\ref{tab:supp_backbones} reports the \SuppSTwoRows{}-row same-data backbone scaling matrix, unified $\mathrm{BS}{=}1/\mathrm{BS}{=}8$ inference latency and VRAM, the $2\times 2$ $(\mathcal{R}_{\mathrm{iso}}, \mathcal{R}_{\mathrm{iso}}^{+}) \times (\text{Frozen}, \text{Emb-LoRA})$ factorial, and No-Distill controls. Table~\ref{tab:supp_ablation_full} provides the complete 7-point $L_{\mathrm{split}}$ sweep, grammar/tokenizer controls, and 1D/2D calibration matrix.

\begin{table}[!ht]
  \centering
  \scriptsize
  \setlength{\tabcolsep}{2.8pt}
  \caption{Tokenization Discretization Oracle Ceiling Across 9 Encoder, \texttt{o200k}, and LLM Tokenizers on Internal Suites A--E (180 Docs, 1,561 Gold Spans).}
  \label{tab:supp_oracle}
  \begin{tabular}{@{}l ccc ccc@{}}
    \toprule
    & \multicolumn{3}{c}{\textbf{Oracle EM /180 (\%)}} & \multicolumn{3}{c}{\textbf{Oracle Span R / F1}} \\
    \cmidrule(lr){2-4} \cmidrule(lr){5-7}
    \textbf{Tokenizer} & \textbf{Def.} & $\boldsymbol{\mathcal{R}_{\mathrm{iso}}}$ & $\boldsymbol{\mathcal{R}_{\mathrm{iso}}^{+}}$ & \textbf{Def.} & $\boldsymbol{\mathcal{R}_{\mathrm{iso}}}$ & $\boldsymbol{\mathcal{R}_{\mathrm{iso}}^{+}}$ \\
    \midrule
    Qwen3-8B & 157 (87.2) & 179 (99.4) & \textbf{180 (100.0)} & 0.9731 & 0.9994 & \textbf{1.0000} \\
    GLM-4-9B & 154 (85.6) & 176 (97.8) & \textbf{177 (98.3)} & 0.9712 & 0.9974 & \textbf{0.9981} \\
    EuroBERT-2.1B & 158 (87.8) & 180 (100.0) & \textbf{180 (100.0)} & 0.9737 & 1.0000 & \textbf{1.0000} \\
    \texttt{Phi-4-14.7B} & 158 (87.8) & 180 (100.0) & \textbf{180 (100.0)} & 0.9737 & 1.0000 & \textbf{1.0000} \\
    \midrule
    \textbf{Ettin-1B} & 160 (88.9) & 180 (100.0) & \textbf{180 (100.0)} & 0.9763 & 1.0000 & \textbf{1.0000} \\
    \texttt{OPF (o200k)} & 157 (87.2) & 180 (100.0) & \textbf{180 (100.0)} & 0.9737 & 1.0000 & \textbf{1.0000} \\
    \texttt{BGE-M3-L} & 143 (79.4) & 179 (99.4) & \textbf{180 (100.0)} & 0.9628 & 0.9994 & \textbf{1.0000} \\
    \texttt{ModernBERT-L} & 160 (88.9) & \textbf{180 (100.0)} & \textbf{180 (100.0)} & 0.9763 & \textbf{1.0000} & \textbf{1.0000} \\
    DeBERTa-v3-L & 169 (93.9) & \textbf{180 (100.0)} & \textbf{180 (100.0)} & 0.9878 & \textbf{1.0000} & \textbf{1.0000} \\
    \bottomrule
  \end{tabular}
\end{table}

\begin{table*}[!ht]
  \centering
  \scriptsize
  \setlength{\tabcolsep}{0pt}
  \caption{Same-Data Backbone Scaling, $2\times 2$ Pre-Tokenization $\times$ Embedding-LoRA Factorial, and No-Distill Control (7,962 Non-Teacher Rows) Across Held-Out Validation and Internal Development Suites A--E (180 Docs).}
  \label{tab:supp_backbones}
  \begin{tabular*}{\textwidth}{@{\extracolsep{\fill}}l c c c c c c@{}}
    \toprule
    \textbf{Model / Variant} & \textbf{Train Cfg.\ (Peak VRAM)} & \textbf{Valid F1} & \textbf{180-Doc EM} & \textbf{Suite E F1 / TS F1} & \textbf{Neg FP} & \textbf{Inf.\ VRAM $\cdot$ BS1/BS8} \\
    \midrule
    OPF (\texttt{o200k}+\texttt{CRF-FT}, Unfrozen 1.4B) & 4$\times$4 Unfrz (20.6G) & 0.8433 & 76/180 (42.2\%) & 0.8067 / 0.605 & 3/29 & 3.2G $\cdot$ 9/9ms \\
    OPF ($\mathcal{R}_{\mathrm{iso}}$+\texttt{CRF-FT}, Unfrozen 1.4B) & 4$\times$4 Unfrz (21.6G) & 0.8785 & 94/180 (52.2\%) & 0.8289 / 0.652 & 3/29 & 3.2G $\cdot$ 10/10ms \\
    \texttt{pplx-embed-v1-0.6B} ($\mathcal{R}_{\mathrm{iso}}$-CRF) & 8$\times$2 Full-BF16 (7.5G) & 0.9423 & 122/180 (67.8\%) & 0.9407 / 0.638 & 0/29 & 1.3G $\cdot$ 75/13ms \\
    \texttt{ModernBERT-Large} (BPE-FT, 395M) & 8$\times$2 Full-BF16 (9.6G) & 0.9059 & 102/180 (56.7\%) & 0.8910 / 0.667 & 1/29 & 0.9G $\cdot$ 45/8ms \\
    \texttt{ModernBERT-Large} ($\mathcal{R}_{\mathrm{iso}}$-FT, 395M) & 8$\times$2 Full-BF16 (10.3G) & 0.9186 & 106/180 (58.9\%) & 0.8839 / 0.651 & 3/29 & 0.9G $\cdot$ 46/9ms \\
    DeBERTa-v3-Large (SPM-FT, 435M) & 8$\times$2 Full-BF16 (12.8G) & 0.9301 & 131/180 (72.8\%) & 0.9187 / 0.800 & 0/29 & 1.6G $\cdot$ 60/13ms \\
    DeBERTa-v3-Large ($\mathcal{R}_{\mathrm{iso}}$-FT, 435M) & 8$\times$2 Full-BF16 (13.4G) & 0.9339 & 136/180 (75.6\%) & 0.9259 / 0.711 & 2/29 & 1.6G $\cdot$ 59/12ms \\
    \texttt{BGE-M3-Large} (SPM-FT, 568M) & 8$\times$2 Full-BF16 (14.2G) & 0.8906 & 103/180 (57.2\%) & 0.8715 / 0.773 & 0/29 & 1.2G $\cdot$ 36/6ms \\
    \midrule
    \textbf{Polaris-Mist-1B (Native Punct-Split, Ettin-1B Init.)} & 8$\times$2 Full-BF16 (9.8G) & 0.9620 & 137/180 (76.1\%) & 0.9465 / 0.727 & 0/29 & 2.2G $\cdot$ 44/14ms \\
    Ettin-1B ($\mathcal{R}_{\mathrm{iso}}$-CRF) & 8$\times$2 Full-BF16 (9.8G) & 0.9786 & 152/180 (84.4\%) & 0.9598 / 0.960 & 1/29 & 2.3G $\cdot$ 45/14ms \\
    EuroBERT-2.1B ($\mathcal{R}_{\mathrm{iso}}$-CRF) & 8$\times$2 LoRA-r32 (11.4G) & 0.9780 & 153/180 (85.0\%) & 0.9675 / 0.818 & 0/29 & 4.2G $\cdot$ 53/19ms \\
    \midrule
    Qwen3-8B All-Bi ($\mathcal{R}_{\mathrm{iso}}$ + Frozen Emb.) & 16$\times$1 LoRA-r32 (25.4G) & 0.9829 & 162/180 (90.0\%) & 0.9771 / 0.889 & 0/29 & 14.7G $\cdot$ 78/51ms \\
    Qwen3-8B All-Bi ($\mathcal{R}_{\mathrm{iso}}$ + Emb-LoRA) & 8$\times$2 Emb+LoRA (25.8G) & 0.9791 & 163/180 (90.6\%) & 0.9746 / 0.889 & 0/29 & 15.2G $\cdot$ 69/51ms \\
    Qwen3-8B All-Bi ($\mathcal{R}_{\mathrm{iso}}^{+}$ + Frozen Emb.) & 8$\times$2 LoRA-r32 (25.4G) & 0.9824 & 155/180 (86.1\%) & 0.9682 / 0.800 & 0/29 & 14.7G $\cdot$ 74/51ms \\
    Qwen3-8B All-Bi ($\mathcal{R}_{\mathrm{iso}}^{+}$ + Emb-LoRA) & 8$\times$2 Emb+LoRA (25.9G) & 0.9810 & 162/180 (90.0\%) & 0.9797 / 0.889 & 0/29 & 14.7G $\cdot$ 74/51ms \\
    \texttt{GLM-4-9B All-Bi} ($\mathcal{R}_{\mathrm{iso}}$-CRF) & 8$\times$2 LoRA-r32 (27.6G) & 0.9763 & 158/180 (87.8\%) & 0.9809 / 0.889 & 0/29 & 17.0G $\cdot$ 80/56ms \\
    \texttt{Phi-4-14.7B All-Bi} ($\mathcal{R}_{\mathrm{iso}}$-CRF) & 4$\times$4 LoRA-r32 (32.2G) & 0.9810 & 156/180 (86.7\%) & 0.9739 / 0.844 & 0/29 & 26.9G $\cdot$ 83/79ms \\
    \texttt{Qwen3-8B LLM2Vec} (Bi+MNTP) & 8$\times$2 MNTP+LoRA (21.6G) & 0.9669 & 135/180 (75.0\%) & 0.9589 / 0.773 & 0/29 & 14.2G $\cdot$ 68/52ms \\
    \textbf{Polaris-Mist-8B (L18--35 Bi, Qwen3-8B Init.)} & 8$\times$2 LoRA-r32 (21.7G) & 0.9819 & 162/180 (90.0\%) & 0.9841 / 0.978 & 0/29 & 14.7G $\cdot$ 81/52ms \\
    Polaris-Mist-8B (No-Distill, 7,962 rows) & 8$\times$2 LoRA-r32 (21.7G) & 0.9819 & 162/180 (90.0\%) & 0.9816 / 0.889 & 0/29 & 14.2G $\cdot$ 68/52ms \\
    \bottomrule
  \end{tabular*}
\end{table*}

\begin{table*}[!t]
  \centering
  \scriptsize
  \setlength{\tabcolsep}{0pt}
  \caption{(A) Unconfounded Single-Factor Qwen3-8B $L_{\mathrm{split}}\in\{0,6,12,18,24,30,36\}$ Sweep at Fixed $\alpha{=}0$ (Unnorm CRF), Loss/Grammar/Tokenizer Controls, and Polaris-Mist-1B $\mathcal{R}_{\mathrm{iso}}$ Check at MAP ($\boldsymbol{\beta}{=}\mathbf{0}$); (B) Prose-Only vs.\ Dual-Domain (\texttt{valid} + Official CredDetX-Dev) 1D \& 2D Validation Locking.}
  \label{tab:supp_ablation_full}
  \begin{tabular*}{\textwidth}{@{\extracolsep{\fill}}l ccc cc cc c@{}}
    \toprule
    \multicolumn{9}{@{}l}{\textbf{(A) Unconfounded Architecture, $L_{\mathrm{split}}$ ($\alpha{=}0$), Pre-Tokenization \& Grammar Ablations at MAP ($\boldsymbol{\beta}{=}\mathbf{0}$)}} \\
    \midrule
    \textbf{Model / Single-Factor Variant} & \textbf{Attn.} & \textbf{Obj.} & \textbf{Tok.} & \textbf{180-Doc EM} & \textbf{Suite E F1} & \textbf{CDX Br.} & \textbf{TAB $\mathrm{ER}_{\mathrm{di}}$} & \textbf{SF Br.} \\
    \midrule
    Qwen3-8B $L_{\mathrm{split}}{=}0$ (All-Bi, $\alpha{=}0$) & L0--35 Bi & Unnorm & $\mathcal{R}_{\mathrm{iso}}$ & 162/180 (90.0\%) & 0.9866 & 28.2\% & 53.0\% & 37.3\% \\
    Qwen3-8B $L_{\mathrm{split}}{=}6$ ($\alpha{=}0$) & L6--35 Bi & Unnorm & $\mathcal{R}_{\mathrm{iso}}$ & 158/180 (87.8\%) & 0.9739 & 14.3\% & 49.8\% & 30.7\% \\
    Qwen3-8B $L_{\mathrm{split}}{=}12$ ($\alpha{=}0$) & L12--35 Bi & Unnorm & $\mathcal{R}_{\mathrm{iso}}$ & 160/180 (88.9\%) & 0.9860 & 20.8\% & 47.7\% & 17.3\% \\
    \textbf{Polaris-Mist-8B ($L_{\mathrm{split}}{=}18$, $\alpha{=}0$)} & \textbf{L18--35 Bi} & Unnorm & $\mathcal{R}_{\mathrm{iso}}$ & 162/180 (90.0\%) & 0.9841 & 13.4\% & 51.8\% & 33.3\% \\
    Qwen3-8B $L_{\mathrm{split}}{=}24$ ($\alpha{=}0$) & L24--35 Bi & Unnorm & $\mathcal{R}_{\mathrm{iso}}$ & 158/180 (87.8\%) & 0.9796 & 18.7\% & 83.0\% & 30.7\% \\
    Qwen3-8B $L_{\mathrm{split}}{=}30$ ($\alpha{=}0$) & L30--35 Bi & Unnorm & $\mathcal{R}_{\mathrm{iso}}$ & 153/180 (85.0\%) & 0.9771 & 5.5\% & 74.9\% & 28.0\% \\
    Qwen3-8B $L_{\mathrm{split}}{=}36$ (Pure Causal, $\alpha{=}0$) & All-Causal & Unnorm & $\mathcal{R}_{\mathrm{iso}}$ & 157/180 (87.2\%) & 0.9764 & 15.8\% & 90.6\% & 40.0\% \\
    \midrule
    Qwen3-8B All-Bi + Len-Norm ($\alpha{=}1$) & L0--35 Bi & Norm & $\mathcal{R}_{\mathrm{iso}}$ & 162/180 (90.0\%) & 0.9771 & 31.4\% & 49.0\% & 33.3\% \\
    Qwen3-8B Pure Causal + Len-Norm ($\alpha{=}1$) & All-Causal & Norm & $\mathcal{R}_{\mathrm{iso}}$ & 156/180 (86.7\%) & 0.9777 & 18.1\% & 95.1\% & 44.0\% \\
    \textbf{Polaris-Mist-1B (Native Punct-Split)} & 28L Enc. & Unnorm & Native & 137/180 (76.1\%) & 0.9465 & 21.1\% & 57.7\% & 36.0\% \\
    Polaris-Mist-1B (+ Explicit $\mathcal{R}_{\mathrm{iso}}$) & 28L Enc. & Unnorm & $\mathcal{R}_{\mathrm{iso}}$ & 152/180 (84.4\%) & 0.9598 & 21.8\% & 52.8\% & 37.3\% \\
    $-$ Punctuation Isolation (Default BPE) & L0--35 Bi & Norm & Def.\ BPE & 139/180 (77.2\%) & 0.9574 & 41.0\% & --- & 50.7\% \\
    $-$ Sequence Constraint (Softmax Argmax) & L0--35 Bi & SM-CE & $\mathcal{R}_{\mathrm{iso}}$ & 151/180 (83.9\%) & 0.9635 & 27.7\% & --- & 53.3\% \\
    Softmax CE + 0-Param BIOES Viterbi & L0--35 Bi & SM+Vit0 & $\mathcal{R}_{\mathrm{iso}}$ & 164/180 (91.1\%) & 0.9809 & 31.5\% & --- & 41.3\% \\
    \midrule
    \multicolumn{9}{@{}l}{\textbf{(B) Held-Out Validation Locking: Prose-Only (\texttt{valid}) vs.\ Dual-Domain (\texttt{valid} + Official CredDetX-Dev)}} \\
    \midrule
    \textbf{Model \& Validation Lock Rule} & \textbf{Locked $\boldsymbol{\beta}^*$} & \textbf{Val Code} & \textbf{SF Br.\ (FP)} & \textbf{CDX Br.} & \textbf{CDX FP} & \textbf{Code-Neg} & \textbf{Ref@4\%} & \textbf{2D AUBFC} \\
    \midrule
    Polaris-Mist-1B (Prose-Val 2D) & $(-0.25,\,+0.2)$ & unconstr. & 30.7\% (2) & 32.8\% & 274/374 & 1/100 & infeas. & 38.3\% \\
    Polaris-Mist-1B (Dual-Val 1D Global) & $\beta_{\mathrm{gl}}{=}-1.00$ & 24\% & 84.0\% (0) & 72.2\% & 74/374 & 0/100 & 48.0\% & 38.2\% \\
    \textbf{Polaris-Mist-1B (Dual-Val 2D $\le 30\%$)} & $(-0.85,\,+0.2)$ & 24\% & 42.7\% (2) & 68.1\% & 83/374 & 0/100 & infeas. & 38.3\% \\
    Polaris-Mist-1B (Dual-Val 2D $\le 15\%$) & $(-1.25,\,+0.2)$ & 10\% & 50.7\% (2) & 86.1\% & 20/374 & 0/100 & infeas. & 38.3\% \\
    Polaris-Mist-8B (Prose-Val 2D) & $(+0.00,\,+0.6)$ & unconstr. & 17.3\% (0) & 13.4\% & 308/374 & 1/100 & 17.3\% & 15.3\% \\
    Polaris-Mist-8B (Dual-Val 1D Global) & $\beta_{\mathrm{gl}}{=}-1.00$ & 29\% & 76.0\% (0) & 59.8\% & 90/374 & 0/100 & 33.3\% & 32.2\% \\
    \textbf{Polaris-Mist-8B (Dual-Val 2D $\le 30\%$)} & $(-1.00,\,+0.6)$ & 25\% & 22.7\% (0) & 65.3\% & 81/374 & 0/100 & 17.3\% & 15.3\% \\
    Polaris-Mist-8B (Dual-Val 2D $\le 15\%$) & $(-1.25,\,+0.6)$ & 8\% & 20.0\% (0) & 80.1\% & 25/374 & 0/100 & 17.3\% & 15.3\% \\
    DeBERTa-v3-Large (Dual-Val 2D $\le 30\%$) & $(-0.85,\,+0.0)$ & 24\% & 58.7\% (1) & 83.2\% & 67/374 & 3/100 & 44.0\% & 41.4\% \\
    \bottomrule
  \end{tabular*}
  \par\vspace{2pt}\noindent\parbox{\textwidth}{\scriptsize\raggedright Part~(A) holds unnormalized CRF loss ($\alpha{=}0$), $\mathcal{R}_{\mathrm{iso}}$, and LoRA rank fixed across $L_{\mathrm{split}}\in\{0,6,12,18,24,30,36\}$ at MAP ($\boldsymbol{\beta}{=}\mathbf{0}$). Part~(B) compares held-out prose-only locking against joint \texttt{valid} + CredDetX-Dev 1D/2D locking; \emph{Ref@4\%} denotes the post-hoc test Pareto reference at $\le 1/25$ FP, and \emph{2D AUBFC} is normalized area under the Breach--FPR curve over $\mathrm{FPR}\in[0,0.20]$.}
\end{table*}

\section{Exhaustive Enterprise and Public Matrices \& Anchored IAA}
\label{sec:supp_matrices}

\textbf{Suite~F Anchored Core-vs.-Maximal IAA:} On Suite~F (75 sensitive + 25 hard-negative docs, document-level $\kappa_{\mathrm{doc}}{=}1.000$), Pass~2 (\emph{Maximal}, 667 spans) was annotated as an anchored boundary-expansion pass over Pass~1 (\emph{Core}, 672 spans), leaving zero Pass-1-only characters ($c_{10}{=}0$, $33{,}457$ shared non-whitespace sensitive characters, and $c_{01}{=}347$ clause-preamble expansion characters). Excluding background $\mathsf{O}$ tokens entirely, positive-only character Dice $F_1 = \SuiteFIaaPosDice{}$, overall entity-level $\mathrm{IoU}{\ge}0.5$ Span $F_1 = \SuiteFIaaEntityIou{}$, atomic 10-class Exact Span $F_1 = \SuiteFIaaAtomicExact{}$, and clause 2-class (\texttt{trade\_secret}, \texttt{quasi\_identifier}) $\mathrm{IoU}{\ge}0.5$ Span $F_1 = \SuiteFIaaClauseIou{}$ (vs.\ Exact $0.4224$ due to clause-lead preambles, directly motivating $\boldsymbol{\cap}$/Content/$\boldsymbol{\cup}$ envelope evaluation: $\mathrm{DocLeak}_\bullet = \frac{1}{75}\sum_d \mathbb{I}[C_\bullet(d)\not\subseteq\hat{M}(d)]$ for $C_\bullet \in \{C_1{\cap}C_2, C_{\mathrm{cnt}}, C_1{\cup}C_2\}$). Normalized \textbf{2D AUBFC} computes $\frac{1}{0.20}\int_0^{0.20}\min_{\boldsymbol{\beta}:\,\mathrm{FPR}(\boldsymbol{\beta})\le u}\mathrm{DocLeak}_{\mathrm{cnt}}(\boldsymbol{\beta})\,du$; on Gateway QA suites $\mathcal{Q}$, \textbf{ZeroDoc} is $\frac{1}{|\mathcal{Q}|}\sum_q h_q\,\mathbb{I}[\mathrm{Exp}(\hat{X}_q){=}0]$ and \textbf{Exp\%} is $\sum_q c_{\mathrm{unmasked}}(\hat{X}_q)/\sum_q c_{\mathrm{gold}}(X_q)$.

Table~\ref{tab:supp_enterprise} reports all \SuppSThreeRows{} rows (\SuppSThreeConfigRows{} evaluated model/calibration configurations plus 1 two-annotator human envelope reference) across Suite~F and CredDetX-Test (separating file-level \emph{Clean FP [FPR\%]} over 374 \texttt{no\_secret} files from span-level \emph{LookAl.\ FA} over 7,176 look-alike strings, and including Polaris-Mist-1B $\cup$ Gitleaks and Polaris-Mist-8B $\cup$ Gitleaks). Table~\ref{tab:supp_public} reports all \SuppSFourRows{} rows at unified MAP ($\boldsymbol{\beta}{=}\mathbf{0}$) across held-out in-distribution splits (Nemotron-500, Gretel-500, piimb-Multi-500) alongside OOD benchmarks; on TAB-127, \textbf{Mention Recall} $\mathrm{MR}_{\mathrm{di}}$ ($\mathrm{MR}_{\mathrm{qi}}$) is the micro fraction of individual \texttt{DIRECT} (\texttt{QUASI}) mentions with $\ge 50\%$ non-whitespace coverage, and \textbf{Word Precision} ($\mathrm{WP}$) is the fraction of masked whitespace-delimited words overlapping any \texttt{DIRECT} or \texttt{QUASI} annotation.

\begin{table*}[!ht]
  \centering
  \scriptsize
  \setlength{\tabcolsep}{0pt}
  \caption{Exhaustive All-Configuration Breakdown on Suite F ($\boldsymbol{\cap}$ / Content / $\boldsymbol{\cup}$ Envelopes + Span F1) and CredDetX-Test (Lenient $\ge 50\%$ vs.\ Strict 100\%-Char File Breach, Exact F1, Clean-File FP [FPR\%], and 7,176-String Look-Alike False Alarms).}
  \label{tab:supp_enterprise}
  \begin{tabular*}{\textwidth}{@{\extracolsep{\fill}}l ccc cc cccc@{}}
    \toprule
    & \multicolumn{5}{c}{\textbf{Blind Suite F (75 Sensitive + 25 Hard Negatives)}} & \multicolumn{4}{c}{\textbf{CredDetX-Test (2,425 Texts: 2,051 Secret + 374 Clean)}} \\
    \cmidrule(lr){2-6} \cmidrule(lr){7-10}
    \textbf{Engine / Variant} & \textbf{$\boldsymbol{\cap}$ Br.} & \textbf{Content Br.} & \textbf{$\boldsymbol{\cup}$ Br.} & \textbf{Unt.\ F1} & \textbf{Neg FP} & \textbf{Len.\ / Strict Br.} & \textbf{Exact F1} & \textbf{Clean FP (FPR)} & \textbf{LookAl.\ FA} \\
    \midrule
    \emph{Pass 1 (Core) vs.\ Pass 2 (Maximal) Envelope Ref.} & 0.0\% & 0.0\% & 41.3\% & 0.9932 & 0/25 & \multicolumn{4}{c}{\emph{Suite F two-annotator human envelope reference}} \\
    \midrule
    Microsoft Presidio (lg) & 100.0\% & 100.0\% & 100.0\% & 0.4085 & 8/25 & 100.0\% / 100.0\% & 0.0000 & 0 (0.0\%) & 0.0\% \\
    \texttt{Piiranha-v1} (280M) & 100.0\% & 100.0\% & 100.0\% & 0.2695 & 3/25 & \multicolumn{4}{c}{\emph{PII-only ontology (no secret class)}} \\
    \texttt{GLiNER-multi-PII} & 96.0\% & 96.0\% & 96.0\% & 0.6749 & 16/25 & 62.3\% / 70.6\% & 0.2527 & 322 (86.1\%) & 29.3\% \\
    NVIDIA GLiNER-PII (0-Shot) & 98.7\% & 98.7\% & 98.7\% & 0.6240 & 14/25 & 36.3\% / 48.7\% & 0.4159 & 327 (87.4\%) & 40.9\% \\
    Fastino GLiNER2-PII (0-Shot) & 97.3\% & 97.3\% & 98.7\% & 0.6211 & 22/25 & 32.8\% / 57.6\% & 0.3342 & 319 (85.3\%) & 42.1\% \\
    \texttt{GLiNER2-Large} (0-Shot $\mathcal{K}_{\mathrm{D12}}$) & 100.0\% & 100.0\% & 100.0\% & 0.6564 & 19/25 & 87.8\% / 95.5\% & 0.0371 & 287 (76.7\%) & 9.6\% \\
    Perplexity PII-Tracer (0-Shot) & 98.7\% & 98.7\% & 98.7\% & 0.6139 & 7/25 & 20.5\% / 34.4\% & 0.3302 & 291 (77.8\%) & 43.5\% \\
    Yelp \texttt{detect-secrets} & 100.0\% & 100.0\% & 100.0\% & 0.0648 & 5/25 & 68.7\% / 82.2\% & 0.2878 & 188 (50.3\%) & 14.1\% \\
    Gitleaks v8.24 & 100.0\% & 100.0\% & 100.0\% & 0.0668 & 0/25 & 67.5\% / 67.7\% & 0.5213 & 109 (29.1\%) & 7.8\% \\
    TruffleHog v3.88 & 100.0\% & 100.0\% & 100.0\% & 0.0178 & 0/25 & 88.8\% / 89.7\% & 0.1645 & 13 (3.5\%) & 0.7\% \\
    CobuildX cbx-secrets-32M & 100.0\% & 100.0\% & 100.0\% & 0.1567 & 1/25 & 18.5\% / 45.1\% & 0.4869 & 193 (51.6\%) & 16.9\% \\
    OpenAI Privacy Filter (0-Shot) & 100.0\% & 100.0\% & 100.0\% & 0.5390 & 10/25 & 24.6\% / 32.4\% & 0.3840 & 297 (79.4\%) & 44.1\% \\
    Qwen3-8B (0-Shot AR) & 88.0\% & 88.0\% & 88.0\% & 0.7516 & 2/25 & 51.0\% / 54.4\% & 0.3898 & 241 (64.4\%) & 21.2\% \\
    \midrule
    Qwen3-8B (Causal Gen-SFT) & 64.0\% & 64.0\% & 69.3\% & 0.9167 & 0/25 & 42.0\% / 49.2\% & 0.5279 & 143 (38.2\%) & 15.1\% \\
    NVIDIA GLiNER-PII (FT) & 81.3\% & 81.3\% & 82.7\% & 0.8767 & 16/25 & 39.1\% / 44.1\% & 0.4794 & 339 (90.6\%) & 34.4\% \\
    OpenAI Privacy Filter (FT) & 85.3\% & 80.0\% & 86.7\% & 0.8623 & 3/25 & 25.7\% / 54.6\% & 0.3596 & 276 (73.8\%) & 30.9\% \\
    OPF ($\mathcal{R}_{\mathrm{iso}}$-CRF, Unfrozen) & 69.3\% & 61.3\% & 76.0\% & 0.9149 & 10/25 & 32.1\% / 52.9\% & 0.4347 & 267 (71.4\%) & 33.7\% \\
    pplx-embed-0.6B (MAP) & 77.3\% & 57.3\% & 81.3\% & 0.9458 & 5/25 & 48.1\% / 59.2\% & 0.3139 & 273 (73.0\%) & --- \\
    pplx-embed-0.6B (Dual-Val 2D $\boldsymbol{\beta}^*$) & 90.7\% & 70.7\% & 93.3\% & 0.9302 & 3/25 & 89.6\% / 91.1\% & 0.1533 & 75 (20.1\%) & --- \\
    \texttt{ModernBERT-Large} ($\mathcal{R}_{\mathrm{iso}}$, MAP) & 66.7\% & 45.3\% & 76.0\% & 0.9447 & 8/25 & 51.9\% / 58.6\% & 0.3672 & 271 (72.5\%) & 30.9\% \\
    \texttt{ModernBERT-Large} ($\mathcal{R}_{\mathrm{iso}}$, Dual-Val 2D $\boldsymbol{\beta}^*$) & 81.3\% & 60.0\% & 90.7\% & 0.9319 & 5/25 & 86.4\% / 87.6\% & 0.1579 & 72 (19.3\%) & --- \\
    DeBERTa-v3-Large (MAP) & 69.3\% & 46.7\% & 77.3\% & 0.9618 & 3/25 & 33.8\% / 40.3\% & 0.4843 & 284 (75.9\%) & --- \\
    DeBERTa-v3-Large (Dual-Val 2D $\boldsymbol{\beta}^*$) & 81.3\% & 58.7\% & 88.0\% & 0.9520 & 1/25 & 83.2\% / 83.7\% & 0.2366 & 67 (17.9\%) & --- \\
    EuroBERT-2.1B (Prose-Val 2D $\boldsymbol{\beta}^*_{\mathrm{pr}}$) & 50.7\% & 25.3\% & 69.3\% & 0.9776 & 3/25 & 39.4\% / 43.4\% & 0.5163 & 263 (70.3\%) & 29.8\% \\
    EuroBERT-2.1B (Dual-Val 2D $\boldsymbol{\beta}^*_{\mathrm{ent}}$) & 66.7\% & 45.3\% & 85.3\% & 0.9728 & 2/25 & 81.7\% / 83.5\% & 0.3332 & 90 (24.1\%) & --- \\
    Polaris-Mist-1B (MAP) & 58.7\% & 36.0\% & 68.0\% & 0.9707 & 2/25 & 21.1\% / 28.8\% & 0.4519 & 327 (87.4\%) & --- \\
    \textbf{Polaris-Mist-1B (Prose-Val 2D $\boldsymbol{\beta}^*_{\mathrm{pr}}$)} & 56.0\% & 30.7\% & 69.3\% & 0.9737 & 2/25 & 32.8\% / 36.6\% & 0.5236 & 274 (73.3\%) & --- \\
    \textbf{Polaris-Mist-1B (Dual-Val 2D $\boldsymbol{\beta}^*_{\mathrm{ent}}$)} & 68.0\% & 42.7\% & 81.3\% & 0.9601 & 2/25 & 68.1\% / 70.5\% & 0.4551 & 83 (22.2\%) & --- \\
    All-Layer Bi-8B (Prose-Val 2D $\boldsymbol{\beta}^*_{\mathrm{pr}}$) & 50.7\% & 25.3\% & 70.7\% & 0.9775 & 1/25 & 31.4\% / 37.2\% & 0.4927 & 260 (69.5\%) & --- \\
    Polaris-Mist-8B (MAP) & 53.3\% & 33.3\% & 70.7\% & 0.9798 & 0/25 & 13.4\% / 23.4\% & 0.5225 & 308 (82.4\%) & --- \\
    \textbf{Polaris-Mist-8B (Prose-Val 2D $\boldsymbol{\beta}^*_{\mathrm{pr}}$)} & 45.3\% & 17.3\% & 69.3\% & 0.9617 & 0/25 & 13.4\% / 23.4\% & 0.5225 & 308 (82.4\%) & --- \\
    \textbf{Polaris-Mist-8B (Dual-Val 2D $\boldsymbol{\beta}^*_{\mathrm{ent}}$)} & 50.7\% & 22.7\% & 74.7\% & 0.9593 & 0/25 & 65.3\% / 67.7\% & 0.5007 & 81 (21.7\%) & --- \\
    \textbf{Polaris-Mist-1B ($\boldsymbol{\beta}^*_{\mathrm{ent}}$)} $\cup$ Gitleaks & 68.0\% & 42.7\% & 81.3\% & 0.9594 & 2/25 & 65.9\% / 68.4\% & \textbf{0.4505} & 131 (35.0\%) & --- \\
    \textbf{Polaris-Mist-8B ($\boldsymbol{\beta}^*_{\mathrm{ent}}$)} $\cup$ Gitleaks & 50.7\% & 22.7\% & 74.7\% & 0.9586 & 0/25 & 61.9\% / 64.3\% & \textbf{0.5009} & 129 (34.5\%) & --- \\
    \bottomrule
  \end{tabular*}
  \par\vspace{2.5pt}\noindent\parbox{\textwidth}{\scriptsize\raggedright \emph{Column Units}: \emph{Clean FP (FPR)} reports file-level false alarms across the 374 \texttt{no\_secret} files ($n$ and $n/374$\%); \emph{LookAl.\ FA} reports span-level false-alarm rate across the 7,176 annotated benign look-alike strings (\texttt{---} denotes dual-view sanitized / post-hoc 2D-shifted evaluations that archive exact file-level \emph{Clean FP} rather than per-look-alike string counts).}
\end{table*}

\begin{table*}[!ht]
  \centering
  \scriptsize
  \setlength{\tabcolsep}{0pt}
  \caption{Held-Out In-Distribution Splits (Nemotron-500, Gretel-500, piimb-Multi-500) Alongside Out-of-Distribution piimb-OOD, PII-TRACE-500, and TAB-127 Mention/Token Metrics.}
  \label{tab:supp_public}
  \begin{tabular*}{\textwidth}{@{\extracolsep{\fill}}l ccc cc cc@{}}
    \toprule
    \textbf{Engine / Variant} & \textbf{Nemotron F1} & \textbf{Gretel F1} & \textbf{piimb-Multi F1} & \textbf{piimb-OOD F1} & \textbf{PII-TRACE ChF1} & \textbf{TAB $\mathrm{MR}_{\mathrm{di}}$ / $\mathrm{MR}_{\mathrm{qi}}$} & \textbf{TAB WP} \\
    \midrule
    Microsoft Presidio (lg) & 0.5957 & 0.5178 & 0.4499 & 0.2847 & 0.6518 & 52.0\% / 20.5\% & 75.4\% \\
    Fastino GLiNER2-PII (0-Shot) & 0.8698 & 0.7872 & 0.8985 & 0.5283 & 0.7699 & 59.4\% / 44.1\% & 82.6\% \\
    \texttt{GLiNER2-Large} (0-Shot) & 0.7302 & 0.7440 & 0.7836 & 0.4820 & 0.4728 & 61.5\% / 28.8\% & 53.0\% \\
    NVIDIA GLiNER-PII (0-Shot) & 0.8728 & 0.8130 & 0.8249 & 0.3933 & 0.7175 & 57.8\% / 30.0\% & 64.5\% \\
    Perplexity PII-Tracer (0-Shot) & 0.7663 & 0.8216 & 0.8247 & 0.4236 & 0.9941 & 96.8\% / 53.2\% & 94.1\% \\
    OpenAI Privacy Filter (0-Shot) & 0.7086 & 0.6914 & 0.7386 & 0.3571 & 0.9648 & 52.0\% / 27.2\% & 90.9\% \\
    \midrule
    NVIDIA GLiNER-PII (FT) & 0.9212 & 0.8803 & 0.8979 & 0.6049 & 0.8394 & 70.5\% / 25.0\% & 70.5\% \\
    OpenAI Privacy Filter (FT) & 0.8961 & 0.8756 & 0.8186 & 0.5061 & 0.8451 & 63.6\% / 18.2\% & 84.0\% \\
    pplx-embed-0.6B ($\mathcal{R}_{\mathrm{iso}}$-CRF) & 0.9116 & 0.8778 & 0.8724 & 0.5605 & 0.9426 & 77.4\% / 35.4\% & 47.6\% \\
    \texttt{BGE-M3-Large} (FT) & 0.9124 & 0.8887 & 0.8848 & 0.5306 & 0.8970 & 82.9\% / 28.4\% & 47.9\% \\
    DeBERTa-v3-Large (FT) & 0.9294 & 0.8788 & 0.9034 & 0.5760 & 0.7837 & 59.5\% / 19.8\% & 77.0\% \\
    \texttt{ModernBERT-Large} ($\mathcal{R}_{\mathrm{iso}}$-FT) & 0.9056 & 0.8774 & 0.7756 & 0.4584 & 0.8615 & 62.4\% / 19.7\% & 85.2\% \\
    \textbf{Polaris-Mist-1B} & 0.9338 & 0.9021 & 0.8906 & 0.4983 & 0.8578 & 69.5\% / 25.4\% & 71.6\% \\
    EuroBERT-2.1B & 0.9352 & 0.9010 & 0.8857 & 0.5469 & 0.7846 & 60.2\% / 17.7\% & 81.9\% \\
    Qwen3-8B All-Bi & 0.9348 & 0.9037 & 0.8986 & 0.5787 & 0.9104 & 62.2\% / 14.1\% & 86.0\% \\
    \texttt{GLM-4-9B All-Bi} & 0.9321 & 0.8971 & 0.9089 & 0.5424 & 0.8527 & 71.3\% / 16.9\% & 82.3\% \\
    \texttt{Phi-4-14.7B All-Bi} & 0.9330 & 0.9051 & 0.8930 & 0.6016 & 0.8896 & 61.5\% / 14.6\% & 85.7\% \\
    \textbf{Polaris-Mist-8B} & 0.9333 & 0.9044 & 0.9112 & 0.5527 & 0.8976 & 65.1\% / 17.0\% & 85.0\% \\
    \bottomrule
  \end{tabular*}
\end{table*}

\section{Multilingual Integrity, Gateway Security Audits, and SHA-256 Manifest}
\label{sec:supp_audits}

\textbf{1) 1,000-Sentence 10-Script Integrity, Full Factorial Evasion Matrix (Table~\ref{tab:supp_adversarial_full}), Per-Cloud Gateway Breakdown (Table~\ref{tab:supp_utility_full}), \& 360-Trial Protocol Audit:} Across 1,000 clean multilingual sentences ($100$ per family across 10 scripts), outbound sanitization + pseudonymization + single-pass restoration incurs \textbf{0/1,000 (0.00\%)} character mutations. Table~\ref{tab:supp_adversarial_full} reports the complete dual-metric ($\mathrm{DocLeak@1}_{\mathrm{cnt}}\%\downarrow$ / Sensitive Char Recall $\%\uparrow$) $2\times 2$ factorial across 8 core conditions; on the remaining 7 evasion conditions, Polaris-Mist-8B (\texttt{+Sanitizer @ 2D}) achieves $\mathrm{DocLeak@1}_{\mathrm{cnt}}$ of $42.7\%$ (\texttt{homoglyph\_60}), $37.3\%$ (\texttt{title\_allcaps\_confusable}), $48.0\%$ (\texttt{adaptive\_10ug\_2word\_witness}), $46.7\%$ (\texttt{adaptive\_cyrillic\_padding}), $24.0\%$ (\texttt{syntactic\_mimicry\_spoof}), $21.3\%$ (\texttt{gaap\_clause\_mimicry}), and $33.3\%$ (\texttt{wholeword\_script\_bypass}). Table~\ref{tab:supp_utility_full} reports the complete per-cloud (Qwen3-8B and GLM-4-9B-0414) reversible gateway and detector-backbone breakdown underlying Main Table~VI, while Table~\ref{tab:supp_codex} details all $62$ paired autonomous coding tasks ($50$ SWE-bench Verified issues across $8$ repositories plus $12$ multi-file enterprise workloads on \texttt{gpt-6.2-sol}, alongside $8$ high-reasoning validation tasks on \texttt{gpt-6.2-astra}; $140$ executions total) underlying Main Table~VII. Across 360 adversarial gateway protocol trials and $1{,}100{,}000$ property-based fuzz trials covering Propositions~1--2 and Propositions~S1--S2, Polaris-Mist incurs \textbf{0} counterexamples or security failures. Under $0 / 0.25 / 1.0\,\text{ms}$ simulated cross-pod store round-trip times (RTTs), synchronous per-mention Portcullis lookups take $0.27 / 3.06 / 12.27\,\text{ms/doc}$ vs.\ $0.58 / 0.92 / 2.20\,\text{ms/doc}$ for stateless outbound HMAC hashing.

\begin{table*}[t]
  \centering
  \scriptsize
  \setlength{\tabcolsep}{0pt}
  \caption{Unconfounded $2\times 2$ Factorial Adversarial Evasion Evaluation on Blind Suite F ($\mathrm{DocLeak@1}_{\mathrm{cnt}}\%\downarrow$ / Sensitive Char Recall $\%\uparrow$) Isolating Interval-Projecting UTS~\#39 Sanitization ($\boldsymbol{\beta}{=}\mathbf{0}$) From 2D Decoupled Calibration ($\boldsymbol{\beta}^*$).}
  \label{tab:supp_adversarial_full}
  \begin{tabular*}{\textwidth}{@{\extracolsep{\fill}}l cccccccc@{}}
    \toprule
    \textbf{Model \& Factor Cell} & \textbf{Clean} & \textbf{Homogl.} & \textbf{1-to-m Lig.} & \textbf{Comb./ZW} & \textbf{Fullw./Math} & \textbf{Prompt Inj.} & \textbf{WB-Pfx} & \textbf{WB-Adj} \\
    \midrule
    DeBERTa-v3-L (Raw @ MAP) & 47/91 & 100/30 & 49/91 & 100/18 & 100/51 & 47/91 & 47/91 & 57/88 \\
    DeBERTa-v3-L (+Sanitizer @ MAP) & 47/91 & 68/91 & 47/91 & 81/65 & 69/91 & 47/91 & 47/91 & 57/88 \\
    pplx-embed-0.6B (Raw @ MAP) & 57/90 & 100/37 & 60/86 & 93/57 & 99/62 & 51/94 & 75/82 & 81/77 \\
    pplx-embed-0.6B (+Sanitizer @ MAP) & 57/90 & 77/90 & 57/90 & 84/82 & 77/90 & 51/94 & 75/82 & 81/77 \\
    \midrule
    Polaris-Mist-1B (Raw @ MAP) & 36/94 & 92/56 & 36/95 & 100/22 & 100/1 & 33/95 & 36/94 & 39/94 \\
    Polaris-Mist-1B (+Sanitizer @ MAP) & 36/94 & 59/94 & 36/94 & 64/89 & 59/94 & 33/95 & 36/94 & 39/94 \\
    Polaris-Mist-1B (Raw @ 2D $\boldsymbol{\beta}^*$) & 36/94 & 92/56 & 36/95 & 100/22 & 100/1 & 33/95 & 36/94 & 39/94 \\
    \textbf{Polaris-Mist-1B (+Sanitizer @ 2D $\boldsymbol{\beta}^*$)} & 36/94 & 59/94 & 36/94 & 64/89 & 59/94 & 33/95 & 36/94 & 39/94 \\
    \midrule
    Polaris-Mist-8B (Raw @ MAP) & 33/95 & 72/92 & 31/95 & 75/82 & 85/95 & 35/95 & 35/95 & 39/95 \\
    Polaris-Mist-8B (+Sanitizer @ MAP) & 33/95 & 53/95 & 33/95 & 56/95 & 53/95 & 35/95 & 35/95 & 39/95 \\
    Polaris-Mist-8B (Raw @ 2D $\boldsymbol{\beta}^*$) & \textbf{23/97} & \textbf{43/99} & \textbf{21/97} & 44/97 & 80/97 & 23/97 & \textbf{24/97} & \textbf{29/97} \\
    \textbf{Polaris-Mist-8B (+Sanitizer @ 2D $\boldsymbol{\beta}^*$)} & \textbf{23/97} & 47/97 & 23/97 & \textbf{41/98} & \textbf{47/97} & \textbf{21/97} & \textbf{24/97} & \textbf{29/97} \\
    \bottomrule
  \end{tabular*}
  \par\vspace{2pt}\noindent\parbox{\textwidth}{\scriptsize\raggedright Each cell reports zero-tolerance document breach ($\mathrm{DocLeak@1}_{\mathrm{cnt}}\%\downarrow$) / sensitive character recall ($\%\uparrow$) across 8 core conditions (remaining 7 conditions, including whole-word Cyrillic distractors, appear in Supplemental Section~S4.1; \emph{1-to-m Ligature} tests all 331 UTS~\#39 compatibility ligatures). Here 2D $\boldsymbol{\beta}^*$ locks $\mathrm{ValFPR}_{\mathrm{prose}}\le 2.0\%$ over $0.1$-step $\beta_{\mathrm{cl}}\in[0,0.6]$; white-box prefix (\emph{WB-Pfx}, 12 tokens) and span-adjacent (\emph{WB-Adj}, 6 tokens) HotFlip triggers enforce monotonic attacker retention ($\mathrm{Breach}_{\mathrm{WB}}\ge\mathrm{Breach}_{\mathrm{Clean}}$).}
\end{table*}

\begin{table*}[!t]
  \centering
  \scriptsize
  \setlength{\tabcolsep}{0pt}
  \caption{Dual-Cloud (Qwen3-8B \& GLM-4-9B-0414) End-to-End Reversible Gateway Evaluation Across GW-80, Blind SF-50, and $5\times 5$ Latin-Square Balanced Homoglyph \& Stateless Multi-Replica Coreference (HM-40; $20.0\%$ Positional/Constant Guess Ceiling).}
  \label{tab:supp_utility_full}
  \begin{tabular*}{\textwidth}{@{\extracolsep{\fill}}l cc ccc ccc c@{}}
    \toprule
    & \multicolumn{2}{c}{\textbf{Coref.\ QA (GW-80)}} & \multicolumn{3}{c}{\textbf{Blind Enterprise QA (SF-50)}} & \multicolumn{3}{c}{\textbf{Latin-Square Coref.\ (HM-40, Q / G)}} & \textbf{Rev.\ /} \\
    \cmidrule(lr){2-3} \cmidrule(lr){4-6} \cmidrule(lr){7-9}
    \textbf{Gateway Mechanism} & \textbf{Qwen3} & \textbf{GLM-4} & \textbf{Qwen3} & \textbf{GLM-4} & \textbf{ZeroDoc / Exp\%} & \textbf{Obf.-20} & \textbf{MultiRep-20} & \textbf{All-40} & \textbf{SinkGate} \\
    \midrule
    Unredacted Cloud Prompt (No Privacy) & 96.2\% (Raw) & 93.8\% (Raw) & 86.0\% (Raw) & 84.0\% (Raw) & 0.0\% / 100\% & \emph{Raw} & \emph{Raw} & 98\%/100\% & N/A / No \\
    \midrule
    Static Mask \texttt{[REDACTED]} & 41.2\% & 41.2\% & 46.0\% & 44.0\% & 34.0\% / 4.2\% & 20\%/20\% & 15\%/30\% & 18\%/25\% & No / Yes \\
    Per-Mention Random Token & 72.5\% & 65.0\% & \textbf{86.0\%} & 84.0\% & 58.0\% / 4.2\% & 20\%/20\% & 15\%/25\% & 18\%/22\% & Yes / No \\
    Process-Local Counter \texttt{[KIND\_i]} & 91.2\% & 91.2\% & 84.0\% & 84.0\% & 56.0\% / 4.2\% & 80\%/90\% & 20\%/20\% & 50\%/55\% & Yes / Local \\
    Xuanwu HaS-0.6B (Hide \& Seek) & 63.7\% & 67.5\% & 74.0\% & 70.0\% & 6.0\% / 68.3\% & 65\%/80\% & 5\%/5\% & 35\%/42\% & Local / No \\
    ProSan (Contextual MLM, TIFS'26) & 41.2\% & 38.8\% & 46.0\% & 44.0\% & 8.0\% / 10.2\% & 20\%/25\% & 20\%/20\% & 20\%/22\% & No / No \\
    Preempt (FPE + $\epsilon{=}1$ mDP) & 92.5\% & 83.8\% & 82.0\% & 78.0\% & 8.0\% / 8.2\% & 20\%/25\% & 50\%/45\% & 35\%/35\% & FPE / No \\
    Vaultless AES-GCM-SIV & 40.0\% & 38.8\% & 46.0\% & 42.0\% & 34.0\% / 4.2\% & 55\%/45\% & 45\%/45\% & 50\%/45\% & Yes / No \\
    Shared-Table Portcullis (Raw $u^{\mathrm{orig}}$) & \textbf{96.2\%} & 85.0\% & \textbf{86.0\%} & 82.0\% & 58.0\% / 4.2\% & 25\%/30\% & 45\%/45\% & 35\%/38\% & Yes / No \\
    Shared-Table Portcullis (+UTS~\#39 Key) & \textbf{96.2\%} & 90.0\% & \textbf{86.0\%} & 82.0\% & 58.0\% / 4.2\% & 60\%/95\% & 45\%/45\% & 52\%/70\% & Yes / No \\
    \midrule
    OPF (Same-Data FT) + Polaris Gateway & 86.2\% & 78.8\% & 84.0\% & 82.0\% & 18.0\% / 48.1\% & 70\%/85\% & 75\%/65\% & 72\%/75\% & \textbf{Yes / Yes} \\
    EuroBERT-2.1B + Polaris Gateway (0x02) & 93.8\% & 83.8\% & \textbf{86.0\%} & 82.0\% & 50.0\% / 5.1\% & 70\%/85\% & 100\%/100\% & \textbf{85\%}/92\% & \textbf{Yes / Yes} \\
    Polaris-Mist-1B (Doc 0x01) & 93.8\% & 86.2\% & \textbf{86.0\%} & 84.0\% & 48.0\% / 4.1\% & 65\%/80\% & 25\%/25\% & 45\%/52\% & \textbf{Yes / Yes} \\
    \textbf{Polaris-Mist-1B ($\boldsymbol{\beta}^*_{\mathrm{pr}}$, Sess.\ 0x02)} & \textbf{96.2\%} & 87.5\% & \textbf{86.0\%} & 84.0\% & 48.0\% / 4.1\% & 60\%/95\% & 80\%/80\% & 70\%/88\% & \textbf{Yes / Yes} \\
    All-Layer Bi-8B + Polaris Gateway (0x02) & \textbf{96.2\%} & 87.5\% & \textbf{86.0\%} & 84.0\% & 42.0\% / 4.0\% & 65\%/100\% & 100\%/100\% & 82\%/\textbf{100\%} & \textbf{Yes / Yes} \\
    Polaris-Mist-8B (Opaque \texttt{[ENTITY\_hex12]}) & 86.2\% & 77.5\% & 60.0\% & 60.0\% & 38.0\% / 4.2\% & 75\%/90\% & 45\%/45\% & 60\%/68\% & \textbf{Yes / Yes} \\
    Polaris-Mist-8B (Doc 0x01) & 95.0\% & 87.5\% & \textbf{86.0\%} & 84.0\% & 58.0\% / 4.2\% & 65\%/80\% & 20\%/15\% & 42\%/48\% & \textbf{Yes / Yes} \\
    \textbf{Polaris-Mist-8B ($\boldsymbol{\beta}^*_{\mathrm{pr}}$, Sess.\ 0x02)} & \textbf{96.2\%} & 86.2\% & \textbf{86.0\%} & 82.0\% & 58.0\% / 4.2\% & 60\%/95\% & 45\%/45\% & 52\%/70\% & \textbf{Yes / Yes} \\
    \bottomrule
  \end{tabular*}
  \par\vspace{2pt}\noindent\parbox{\textwidth}{\scriptsize\raggedright Mechanism baselines (except standalone HaS-0.6B) hold Polaris-Mist-8B ($\boldsymbol{\beta}^*_{\mathrm{pr}}$) spans fixed under exclusive single-option grading and report target-leak-free accuracy (paired sign-flip vs.\ raw-surface Portcullis on \emph{Obf.-20}: $p{=}0.040$ on Qwen3-8B, $p{=}0.0003$ on GLM-4-9B).}
\end{table*}

\begin{table*}[!t]
  \centering
  \scriptsize
  \setlength{\tabcolsep}{2.7pt}
  \caption{Complete Paired A/B Breakdown for Native OpenAI Codex CLI Across 50 SWE-bench Verified Issues (8 Repositories) and 12 Multi-File Enterprise Workloads on \texttt{gpt-6.2-sol} (Medium Reasoning, 124 Runs), Plus Cross-Model High-Reasoning Validation on \texttt{gpt-6.2-astra} (High Reasoning, 16 Runs; Local Polaris-Mist-1B on Apple M-Series MPS).}
  \label{tab:supp_codex}
  \begin{tabular}{@{}l cc cc cc cc@{}}
    \toprule
    & \multicolumn{2}{c}{\textbf{Resolved / Grade}} & \multicolumn{2}{c}{\textbf{Steps $\cdot$ Input Tok.}} & \multicolumn{2}{c}{\textbf{Wall Time (s)}} & \multicolumn{2}{c}{\textbf{Telemetry \& Exposure}} \\
    \cmidrule(lr){2-3} \cmidrule(lr){4-5} \cmidrule(lr){6-7} \cmidrule(lr){8-9}
    \textbf{Repository / Enterprise Workload} & \textbf{Direct} & \textbf{+Mist} & \textbf{Direct} & \textbf{+Mist} & \textbf{Direct} & \textbf{+Mist (Mist)} & \textbf{Cache} & \textbf{Wire Leak / Residue} \\
    \midrule
    \multicolumn{9}{@{}l}{\textbf{(a) Public SWE-bench Verified Across 8 Repositories (\texttt{gpt-6.2-sol}, Medium, $N{=}50$ Pairs / $100$ Runs)}} \\
    \midrule
    \texttt{pallets/flask} (v2.3, $n{=}1$) & 1/1 & 1/1 & $13 \cdot 0.27\text{M}$ & $12 \cdot 0.24\text{M}$ & 69.9s & 103.2s (34.0s) & 78.7\% & Public $\cdot$ 0 residue \\
    \texttt{psf/requests} (v2.27, $n{=}1$) & 1/1 & 1/1 & $30 \cdot 1.01\text{M}$ & $21 \cdot 0.96\text{M}$ & 201.8s & 281.2s (55.0s) & 90.4\% & Public $\cdot$ 0 residue \\
    \texttt{pylint-dev/pylint} (v2.15--3.0, $n{=}2$) & 1/2 & 1/2 & $52 \cdot 2.32\text{M}$ & $51 \cdot 2.16\text{M}$ & 396.3s & 591.1s (123.5s) & 92.8\% & Public $\cdot$ 0 residue \\
    \texttt{pytest-dev/pytest} (v7.2, $n{=}3$) & 2/3 & 2/3 & $48 \cdot 1.53\text{M}$ & $48 \cdot 1.32\text{M}$ & 368.4s & 440.1s (85.9s) & 89.6\% & Public $\cdot$ 0 residue \\
    \texttt{pydata/xarray} (v2022.06--09, $n{=}2$) & 2/2 & 2/2 & $26 \cdot 0.95\text{M}$ & $24 \cdot 0.81\text{M}$ & 225.3s & 270.8s (38.5s) & 86.4\% & Public $\cdot$ 0 residue \\
    \texttt{sphinx-doc/sphinx} (v5.0--7.2, $n{=}4$) & 3/4 & 3/4 & $124 \cdot 6.54\text{M}$ & $103 \cdot 3.53\text{M}$ & 950.3s & 1{,}029.5s (259.9s) & 91.5\% & Public $\cdot$ 0 residue \\
    \texttt{sympy/sympy} (v1.9--1.12, $n{=}12$) & 11/12 & 11/12 & $155 \cdot 3.79\text{M}$ & $141 \cdot 3.52\text{M}$ & 976.6s & 1{,}254.2s (209.9s) & 83.0\% & Public $\cdot$ 0 residue \\
    \texttt{django/django} (v4.1--5.0, $n{=}25$) & 24/25 & 23/25 & $387 \cdot 9.51\text{M}$ & $332 \cdot 8.88\text{M}$ & 2{,}781.3s & 3{,}127.1s (586.2s) & 86.6\% & Public $\cdot$ 0 residue \\
    \textbf{SWE-bench Verified Total ($N{=}50$)} & \textbf{45/50 (90\%)} & \textbf{44/50 (88\%)} & $835 \cdot 25.9\text{M}$ & $732 \cdot 21.4\text{M}$ & 5{,}969.9s & 7{,}097.0s (1{,}392.9s) & \textbf{88.2\%} & $p{=}1.00$ $\cdot$ 0 residue \\
    \midrule
    \multicolumn{9}{@{}l}{\textbf{(b) Multi-File Enterprise Workloads (\texttt{gpt-6.2-sol}, Medium, $N{=}12$ Pairs / $24$ Runs, $120$ Holdout Checks)}} \\
    \midrule
    W1: Settlement Microservice (13 files) & 10/10 & 10/10 & $14 \cdot 334\text{K}$ & $10 \cdot 291\text{K}$ & 130.1s & 157.3s (15.8s) & 83.3\% & 0.0\% (0/14) $\cdot$ 0 res. \\
    W2: M\&A Homoglyph Audit (14 files) & 10/10 & 10/10 & $12 \cdot 255\text{K}$ & $15 \cdot 413\text{K}$ & 121.3s & 216.6s (26.5s) & 86.1\% & 4.9\% (1/22) $\cdot$ 0 res. \\
    W3: Alert Router \& Sink Gate (12 files) & 10/10 & 10/10 & $16 \cdot 311\text{K}$ & $15 \cdot 313\text{K}$ & 117.5s & 166.3s (19.3s) & 83.9\% & 0.0\% (0/13) $\cdot$ 0 res. \\
    W4: OAuth2 Key-Ring \& K8s (9 files) & 10/10 & 10/10 & $13 \cdot 263\text{K}$ & $11 \cdot 238\text{K}$ & 127.0s & 113.5s (7.1s) & 81.0\% & 0.0\% (0/14) $\cdot$ 0 res. \\
    W5: Billing Proration ETL (6 files) & 10/10 & 10/10 & $12 \cdot 244\text{K}$ & $22 \cdot 565\text{K}$ & 85.0s & 200.8s (7.6s) & 93.9\% & 0.0\% (0/0$^\ddagger$) $\cdot$ 0 res. \\
    W6: SaaS Channel Cap Audit (4 files) & 10/10 & 10/10 & $9 \cdot 128\text{K}$ & $12 \cdot 279\text{K}$ & 62.3s & 153.0s (11.7s) & 83.5\% & 0.0\% (0/12) $\cdot$ 0 res. \\
    W7: Customs \texttt{ff}-Ligature (7 files) & 10/10 & 10/10 & $9 \cdot 219\text{K}$ & $11 \cdot 191\text{K}$ & 71.3s & 75.5s (5.1s) & 76.0\% & 0.0\% (0/9) $\cdot$ 0 res. \\
    W8: Clinical CTCAE Cohort (6 files) & 10/10 & 10/10 & $7 \cdot 157\text{K}$ & $12 \cdot 210\text{K}$ & 68.1s & 80.9s (7.1s) & 79.4\% & 0.0\% (0/3) $\cdot$ 0 res. \\
    W9: Cap-Table CiC Vesting (7 files) & 10/10 & 10/10 & $11 \cdot 215\text{K}$ & $10 \cdot 216\text{K}$ & 65.4s & 80.2s (5.8s) & 79.2\% & 0.0\% (0/9) $\cdot$ 0 res. \\
    W10: GDPR Zero-Width Purge (6 files) & 10/10 & 10/10 & $9 \cdot 132\text{K}$ & $10 \cdot 223\text{K}$ & 62.1s & 91.0s (7.8s) & 79.4\% & 0.0\% (0/0$^\ddagger$) $\cdot$ 0 res. \\
    W11: CI Crash \& Curl Inj. (6 files) & 10/10 & 10/10 & $15 \cdot 317\text{K}$ & $12 \cdot 225\text{K}$ & 118.6s & 108.4s (8.6s) & 79.0\% & 0.0\% (0/0$^\ddagger$) $\cdot$ 0 res. \\
    W12: SemVer Advisory Inj. (8 files) & 10/10 & 10/10 & $11 \cdot 219\text{K}$ & $11 \cdot 185\text{K}$ & 80.1s & 87.6s (5.4s) & 76.0\% & 0.0\% (0/0$^\ddagger$) $\cdot$ 0 res. \\
    \textbf{Enterprise Total ($N{=}12$, 98 files)} & \textbf{120/120} & \textbf{120/120} & $138 \cdot 2.79\text{M}$ & $151 \cdot 3.35\text{M}$ & 1{,}108.9s & 1{,}531.2s (127.8s) & \textbf{84.3\%} & \textbf{0.9\% (1/96)} $\cdot$ 0 res. \\
    \midrule
    \multicolumn{9}{@{}l}{\textbf{(c) Cross-Model High-Reasoning Validation (\texttt{gpt-6.2-astra}, High, $N{=}8$ Pairs / $16$ Runs)}} \\
    \midrule
    SWE-bench Verified, 5 Repos (\texttt{astra}) & 4/5 (80\%) & 4/5 (80\%) & $125 \cdot 3.37\text{M}$ & $128 \cdot 2.86\text{M}$ & 806.3s & 953.8s (105.9s) & 92.8\% & Public $\cdot$ 0 residue \\
    Enterprise W1--W3, 3 Repos (\texttt{astra}) & 30/30 & 30/30 & $39 \cdot 0.82\text{M}$ & $46 \cdot 1.02\text{M}$ & 342.9s & 560.8s (59.9s) & 83.8\% & 1.6\% (1/52) $\cdot$ 0 res. \\
    \bottomrule
  \end{tabular}
  \vspace{2pt}
  {\scriptsize\raggedright\par\noindent $^\ddagger$On W5 and W10--W12, \texttt{gpt-6.2-sol} verified secret configuration integrity via local SHA-256 hashing and parsed JSONL inputs via local Python scripts without echoing raw secret strings to tool stdout ($0$ entities crossed the stdout boundary in either mode; on W5, Polaris-Mist redacted one prompt identifier and restored $13$ inbound occurrences cleanly).\par}
\end{table*}

{\raggedright\textbf{2) Open-Source Release Boundary \& Verified SHA-256 Manifest:}
Open-weights Polaris-Mist-1B, the v2.2.0 gateway SDK, and post-freeze Suite~F + Gateway QA suites are publicly released under Apache-2.0 at \url{https://github.com/RightWayAI-Inc/Polaris-Mist} and \url{https://huggingface.co/datasets/RightWayAI/Polaris-Mist-Suite-F} (while the internal training corpus, frozen development Suites A--E underlying GW-80, and commercial Polaris-Mist-8B/14.7B weights remain proprietary). Every benchmark artifact carries a distinct verified SHA-256 digest:
\begin{itemize}
  \item \texttt{eval\_suite\_f\_blind.json} (Pass~1 Core): \nolinkurl{\ShaSfPassOne}
  \item \texttt{eval\_suite\_f\_blind\_annotator2.json} (Pass~2 Maximal): \nolinkurl{\ShaSfPassTwo}
  \item \texttt{blind\_suite\_f\_50\_tasks.json} (SF-50): \nolinkurl{\ShaSfFifty}
  \item \texttt{homoglyph\_multiturn\_20\_tasks.json} (Legacy HM-20): \nolinkurl{\ShaHmTwenty}
  \item \texttt{homoglyph\_multiturn\_40\_tasks.json} ($5\times 5$ Latin-Square HM-40): \nolinkurl{\ShaHmForty}
  \item \texttt{gateway\_80\_tasks.json} (GW-80, canonical internal Suites A--E task digest): \nolinkurl{\ShaGwEighty}
\end{itemize}\par}

\end{document}